\documentclass[preprint,12pt]{elsarticle}

\usepackage[T1]{fontenc}
\usepackage[utf8]{inputenc}
\usepackage{lmodern}
\usepackage{microtype}
\usepackage{amsmath}
\usepackage{graphicx,tikz}
\usepackage{booktabs}
\usepackage{tabularx}
\usepackage[a4paper,margin=28mm]{geometry}
\usepackage{needspace}
\usepackage{placeins}
\usepackage{etoolbox}
\patchcmd{\subsection}{\itshape}{\upshape}{}{}
\patchcmd{\pprintMaketitle}{\elsauthors\par\vskip10pt}{\elsauthors\par\vskip4pt}{}{}
\patchcmd{\pprintMaketitle}{\itshape\elsaddress\par\vskip36pt}
  {\upshape\elsaddress\par\vskip6pt}{}{}
\providecommand{\keywordtitle}[1]{}
\keywordtitle{\upshape Keywords}
\usepackage{xurl}
\usepackage{xcolor,fvextra}
\usepackage[hidelinks]{hyperref}
\begin{document}

\begin{frontmatter}
\title{Masonry Dojo: Benchmarking Precision Robotic Manipulation Using Chalk Lines as Spatial References}
\author{Kichang Choi}
\author{Hongjo Kim\corref{cor1}}
\cortext[cor1]{Corresponding author: Hongjo Kim (\href{mailto:hongjo@yonsei.ac.kr}{hongjo@yonsei.ac.kr})}
\affiliation{organization={Department of Civil and Environmental Engineering, Yonsei University},city={Seoul},country={Republic of Korea}}
\patchcmd{\elsauthors}{\itshape}{\upshape}{}{}
\begin{abstract}
Construction robots must infer component locations from site markings and design dimensions. Learning this relationship across layouts from limited demonstrations poses a challenge. We propose using chalk lines as spatial references for masonry controlled by multimodal large language models (LLMs) and introduce Masonry Dojo, an NVIDIA Isaac Sim benchmark. Across 20 layouts, we compared LLMs given no masonry demonstrations with imitation learning and vision-language-action policies trained or fine-tuned on 100 expert demonstrations. Claude Opus~5.6 selected viewpoints, computed targets, and placed all 60 brick centers within 5~mm along both axes. Diffusion Policy, the strongest trained baseline, placed 14 within tolerance. On the eight layouts where both filled all positions, median sums of placement errors were 2.71 and 19.65~mm, respectively. These findings suggest that LLMs could automate precision construction without task demonstrations by interpreting construction instructions and adapting motions to unexpected conditions.
\end{abstract}
\end{frontmatter}

\raggedbottom
\section{Introduction}
\label{sec:introduction}
Construction robots must adapt their motions to changing site conditions while maintaining the accuracy specified in the design~\cite{xu2024guide,lundeen2019adaptive,adel2024adaptive}. In masonry, changing the location and orientation of a wall changes every brick target even when brick dimensions and joint widths remain the same. Each brick placed also changes the space available to move the next one. If the robot uses the preceding brick to set the joint width, a placement error can carry over to subsequent bricks. An error in the estimated wall direction also affects successive placements. Consider three bricks placed at a center spacing of 200~mm. Even if the first center is correct, a direction error of $1^\circ$ displaces the third center by about 7~mm across the wall. The robot must therefore locate each successive target relative to a common wall reference.

\begin{figure}[!t]
\centering
\includegraphics[width=\linewidth]{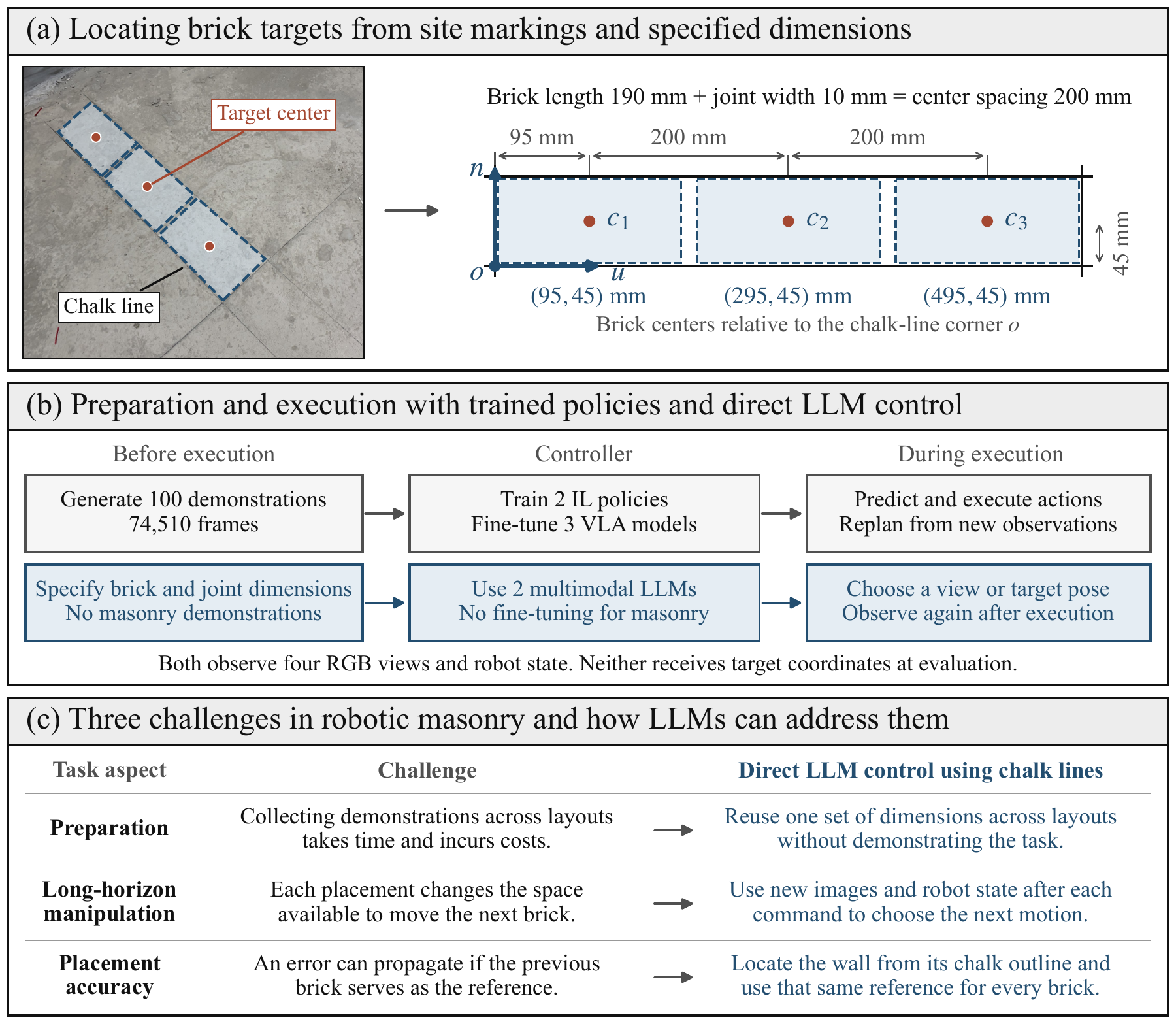}
\caption{Robotic masonry using chalk lines as spatial references. (a) Dashed outlines and dots superimposed on the site photograph illustrate the targets. The diagram shows how the markings and dimensions define the three brick centers. (b) Imitation learning (IL) and vision-language-action (VLA) policies compared with direct control by large language models (LLMs). (c) How LLMs can address task preparation, long-horizon manipulation, and placement accuracy.}
\label{fig:motivation}
\end{figure}

To accommodate changes on site, researchers have adjusted robot paths and poses using measurements of component geometry~\cite{jin2021binding,wang2024plastering,adel2024adaptive} and used imitation learning (IL) to teach robots motions demonstrated by experts~\cite{sun2026rebar}. Collecting demonstrations across component geometries and layouts requires considerable preparation~\cite{kareer2025egomimic}. Researchers have sought to reduce this burden by generating demonstrations in simulation and pretraining generalist policies on demonstrations from multiple tasks~\cite{sun2026rebarsim,oxe2024rtx,ghosh2024octo}. Vision-language-action (VLA) models can use both images and instructions to predict actions~\cite{shukor2025smolvla,zheng2025xvla}. In masonry, however, the transfer paths observed in demonstrations vary with wall position and orientation. To achieve the same accuracy on a new layout, a robot must identify which features in the image define the construction reference and infer how the design dimensions relate to that reference. In long-horizon manipulation, the outcomes of earlier actions may also require changes in the order of operations and the approach to subsequent components~\cite{yu2026brickcraft}. An open question is whether policies trained on limited task demonstrations can infer these spatial relationships and respond to unexpected events while maintaining precision through the final placement.

Researchers began using large language models (LLMs) to select the next action based on the task instruction and the current state. Early approaches used LLMs to select pretrained skills or generate robot control programs~\cite{ichter2023saycan,liang2023codeaspolicies}. More recently, researchers have used a multimodal LLM as a policy that directly specifies the next end-effector pose and gripper action from the instruction, camera images, and robot state~\cite{zhang2026unexpectedrobotpolicy,zhou2026directrobotcontrol}. The operator specifies the desired outcome, and the model observes the result of each action to choose the next command without task demonstrations or fine-tuning. Using this approach, GPT-6 Astra achieved a higher mean success rate than all 40 public policies evaluated across 42 tasks in RoboDojo-Sim. On precision and long-horizon tasks, however, it scored below DM0.5, the public policy with the highest mean success rate~\cite{chen2026robodojo,zhang2026unexpectedrobotpolicy}. How an LLM locates individual targets and how accurately it places successive components remain open questions for construction tasks that require both capabilities.

We investigate whether a multimodal LLM can serve as a policy for a construction robot using masonry as the test case. Masonry crews use chalk lines to transfer the designed position and orientation of a wall to the floor~\cite{park2022marking,xu2021bricklayout}. As Figure~\ref{fig:motivation}a shows, the lines mark the wall outline and leave individual brick locations unmarked. We propose using these chalk lines as spatial references for the LLM to locate individual brick targets. The operator specifies the common brick dimensions and joint width once. The LLM selects viewpoints to locate and orient the chalk outline, then computes individual targets from image coordinates and the specified dimensions. It checks the outcome of grasping and transport and adjusts the next motion when events depart from expectations. In this approach, the LLM uses the construction instruction and observations to devise the motions required for each layout without prior demonstrations of transfer paths or responses to individual contingencies.

The general-purpose robot manipulation benchmark RoboDojo evaluates task progress separately from final success~\cite{chen2026robodojo}. Inspired by this distinction, we propose Masonry Dojo, a benchmark in NVIDIA Isaac Sim for evaluating placement accuracy in masonry using chalk lines as spatial references. Masonry Dojo tracks how robots pick up and transport bricks and measures whether each brick and the entire layout meet placement tolerances relative to the chalk outline. On 20 layouts with different wall positions and orientations, we compared two LLMs given no masonry demonstrations with five policies trained or fine-tuned on the same 100 expert demonstrations (Figure~\ref{fig:motivation}b). All systems could see the markings in camera images and none received individual target coordinates. Figure~\ref{fig:motivation}c summarizes how the LLMs can use these observations and the task instructions to address the three challenges in masonry. We instructed each system to place three bricks in sequence and examined the final layouts and execution records to identify where performance differed. We also traced how Claude Opus~5.6 used observations of the markings to guide placement and varied the information in its prompt on 20 separate layouts.

\Needspace{13\baselineskip}
We address three research questions.
\begin{itemize}
\item \textbf{RQ1.} As wall position and orientation vary, how accurately can multimodal LLMs place bricks using chalk lines and dimensions without masonry demonstrations or individual target coordinates?
\item \textbf{RQ2.} On the same 20 layouts in Masonry Dojo, how do LLMs and demonstration-trained policies compare in per-brick position error and the proportion of layouts with all three bricks within tolerance?
\item \textbf{RQ3.} How does Opus use observations of the chalk lines to locate each brick target, and how does placement accuracy vary with the information in the prompt?
\end{itemize}

\Needspace{6\baselineskip}
This study makes three contributions.

First, we present a method for an LLM to locate individual components by combining site markings with design dimensions in the task instruction. The operator specifies dimensions common to all walls once. The LLM selects viewpoints and end-effector motions during execution as wall position and orientation vary.

Second, we propose Masonry Dojo to extend construction robot evaluation from task progress to the accuracy of successive placements relative to site markings. It distinguishes the numbers of bricks lifted and positions filled, the position error of each brick, and the number of layouts in which every brick meets tolerance.

Third, we compare seven systems on identical layouts and use execution records to examine successes and failures during observation, target estimation, transport, and placement. We also examine how accuracy varies when the prompt omits construction specifications or equipment details or includes additional handling rules and placement procedures.

Without masonry demonstrations, Claude Opus~5.6 and Claude Fable~5.2 placed all three bricks within tolerance on 100\% and 90\% of the layouts, respectively. None of the five policies trained or fine-tuned on 100 expert demonstrations met this criterion on any layout. With no individual target coordinates provided, Opus selected viewpoints, calculated all three targets, and revised the lifting procedure for subsequent bricks when it detected slippage during the first lift. These findings suggest that the ability of LLMs to reason about spatial relationships and respond to unexpected events could reduce reliance on task demonstrations while maintaining precision across successive placements under changing site conditions.
\FloatBarrier
\section{Related work}
\label{sec:related_work}
\subsection{From imitation learning to robot control with language models}

When it is difficult to specify how a robot should move under each site condition, imitation learning offers a way to learn the relationship between observations and actions from expert demonstrations. For ceiling tile installation, researchers extracted changes in tile pose from videos of workers to teach a robot how to transport the tiles~\cite{liang2020teaching}. For rebar insertion and tying, learned motions were combined with visual feedback and reinsertion procedures to address errors during execution~\cite{sun2026rebar}. In such contact tasks, the next motion must start from the state left by the preceding action. Action Chunking with Transformers (ACT) grouped successive actions into chunks to shorten the effective horizon over which the policy learns~\cite{zhao2023act}. Diffusion Policy learned a distribution over action sequences to represent alternative motions consistent with an observation and replanned after executing part of a sequence~\cite{chi2023diffusion}.

Applying these policies to a new task raises the question of how to obtain demonstrations. To reduce the burden of repeatedly arranging physical bars, RebarSim trained a teacher policy with access to simulator state and transferred its behavior to a policy using images and robot state~\cite{sun2026rebarsim}. Open X-Embodiment pooled demonstrations across robots, and Octo used the pooled data to pretrain a policy for adaptation to new robots and tasks~\cite{oxe2024rtx,ghosh2024octo}. Vision-language-action (VLA) models predict actions from images and language instructions. SmolVLA focused on reducing the computational cost of training and deployment, while X-VLA addressed joint training on data from different robots~\cite{shukor2025smolvla,zheng2025xvla}. Trained across diverse tasks, $\pi_{0.5}$ performed multistep cleaning tasks in previously unseen homes~\cite{physicalintelligence2025pi05}. We included these three pretrained VLA models alongside two IL policies trained from scratch on masonry demonstrations.

Approaches to robot control with language models differ in how the robot translates an instruction into motion. SayCan selected skills relevant to the instruction that the robot was likely to execute successfully in its current state~\cite{ichter2023saycan}. Inner Monologue used textual feedback on action outcomes to revise the plan~\cite{huang2023inner}. Code as Policies generated programs that called control functions based on perception outputs~\cite{liang2023codeaspolicies}. In brick stacking, ActionReasoning used measured three-dimensional states to plan waypoints with LLMs~\cite{wang2026actionreasoning}. When installation targets must first be located on site, the robot must also decide what to observe and where to move to obtain those observations.

Recent work on multimodal LLMs as policies allows the same model to interpret camera images and specify the next end-effector pose and gripper command~\cite{zhang2026unexpectedrobotpolicy,zhou2026directrobotcontrol}. The ability to alternate observation and manipulation without task demonstrations makes this approach relevant to construction. The preparation required of a worker, however, depends on whether it suffices to specify the construction requirements or the worker must also explain how to inspect the site and compute target locations. We therefore trace the actions from observing the chalk lines to placing the bricks and compare performance across prompts that vary in content and detail.

\subsection{Manipulation benchmarks and placement accuracy in masonry}

As policies began to perform a wider range of tasks, success rates on individual tasks provided limited information about the conditions under which robots struggled. RoboDojo was designed to evaluate generalist policies in simulation and on physical robots. Its simulation suite distinguishes generalization, memory, precision, long-horizon execution, and the ability to follow open-vocabulary instructions. It tracks progress within a task as well as final success~\cite{chen2026robodojo}. In masonry, this distinction separates a robot that fails to lift a brick from one that moves every brick but misses the installation targets.

Assembly also requires assessing the geometry left by a sequence of actions. To evaluate precision beyond whether an object reached a goal region, RoboBuilder measured three-dimensional center errors and shape overlap. On RoboBuilder-Long, GPT-6 Astra with projected design drawings and the Codex harness completed all steps in seven of 15 assemblies. In only one did every component center finish within 10~mm of its target~\cite{bhat2026robobuilder}. JARVIS assessed how faithfully robots followed diagrams in visual manuals by considering absolute positions, relationships to supporting components, assembly order, and completion~\cite{ding2026jarvis}. For masonry, this means that even with the correct placement order and spacing, the completed wall must still be checked against its intended location.

In masonry, the spatial reference used to locate each target also matters. BrickCraft anchored each step of interlocking block assembly to a previously assembled block and overlaid guidance on robot images so that learned skills could be reused across steps~\cite{yu2026brickcraft}. Physical masonry systems have used localization and visual guidance to position robots and place bricks~\cite{giftthaler2017fabricator,vohra2021endtoend,xie2025brickpilot}. For example, the In situ Fabricator relied on stable surrounding geometry to recover its pose after moving its base~\cite{giftthaler2017fabricator}. BrickPilot integrated computer vision with flight control so a drone could identify, grasp, and place standard bricks~\cite{xie2025brickpilot}. In our task the base stays fixed while the wall moves and rotates. Even exact knowledge of the robot pose leaves the individual brick targets to be determined for each layout.

Prior construction robots followed chalk lines to detect separately marked work points~\cite{bock2000planning} or transformed line coordinates from images into robot coordinates~\cite{lee2021chalk}. In masonry the markings outline the wall, and the targets within that outline depend on brick dimensions and joint width. Masonry Dojo leaves the controller to locate targets from the visible outline and task instruction. The evaluator uses the independently recorded wall pose to assess each brick and the layout as a whole. Table~\ref{tab:related_evaluation} compares task inputs, control methods, and evaluation criteria across these studies.

\begin{table}[!htbp]
    \centering
\caption{Task inputs, robot control, and criteria for evaluating manipulation.}
    \label{tab:related_evaluation}
    \small
    \setlength{\tabcolsep}{5pt}
    \begin{tabularx}{\linewidth}{@{}>{\raggedright\arraybackslash}p{0.245\linewidth}*{3}{>{\raggedright\arraybackslash}X}@{}}
        \toprule
        Study & Task and inputs & Control paradigm & Outcomes measured \\
        \midrule
BrickPilot~\cite{xie2025brickpilot} & Vision-guided masonry & Dedicated aerial system & Brick placement accuracy \\
JARVIS~\cite{ding2026jarvis} & Block assembly from diagrams & Multiple systems & Relative pose, absolute position and completion \\
        ActionReasoning~\cite{wang2026actionreasoning} & Brick stacking from measured 3D states & Multi-LLM waypoint planning & Placement pose and overlap \\
        BrickCraft~\cite{yu2026brickcraft} & Interlocking block assembly from rules & High-level planning with learned visuomotor skills & Assembly stages completed \\
        RoboDojo~\cite{chen2026robodojo,zhang2026unexpectedrobotpolicy} & General manipulation from RGB and state & Learned policies or frozen direct LLM control & Task success and stage progress \\
        RoboBuilder~\cite{bhat2026robobuilder} & Precision assembly from text or projections & Learned policies and LLMs (with/without code) & 3D center error and shape overlap \\
        \midrule
Masonry Dojo (this study) & Wall outline in camera views & Two LLMs and five learned policies & Pickup, per-brick and layout accuracy, prompt sensitivity \\
        \bottomrule
    \end{tabularx}
\end{table}
\FloatBarrier
\section{Masonry Dojo and evaluation methods}
\label{sec:methods}

\subsection{Target centers in the wall frame}
\label{sec:task}

\begin{figure}[!htbp]
    \centering
    \includegraphics[width=\linewidth]{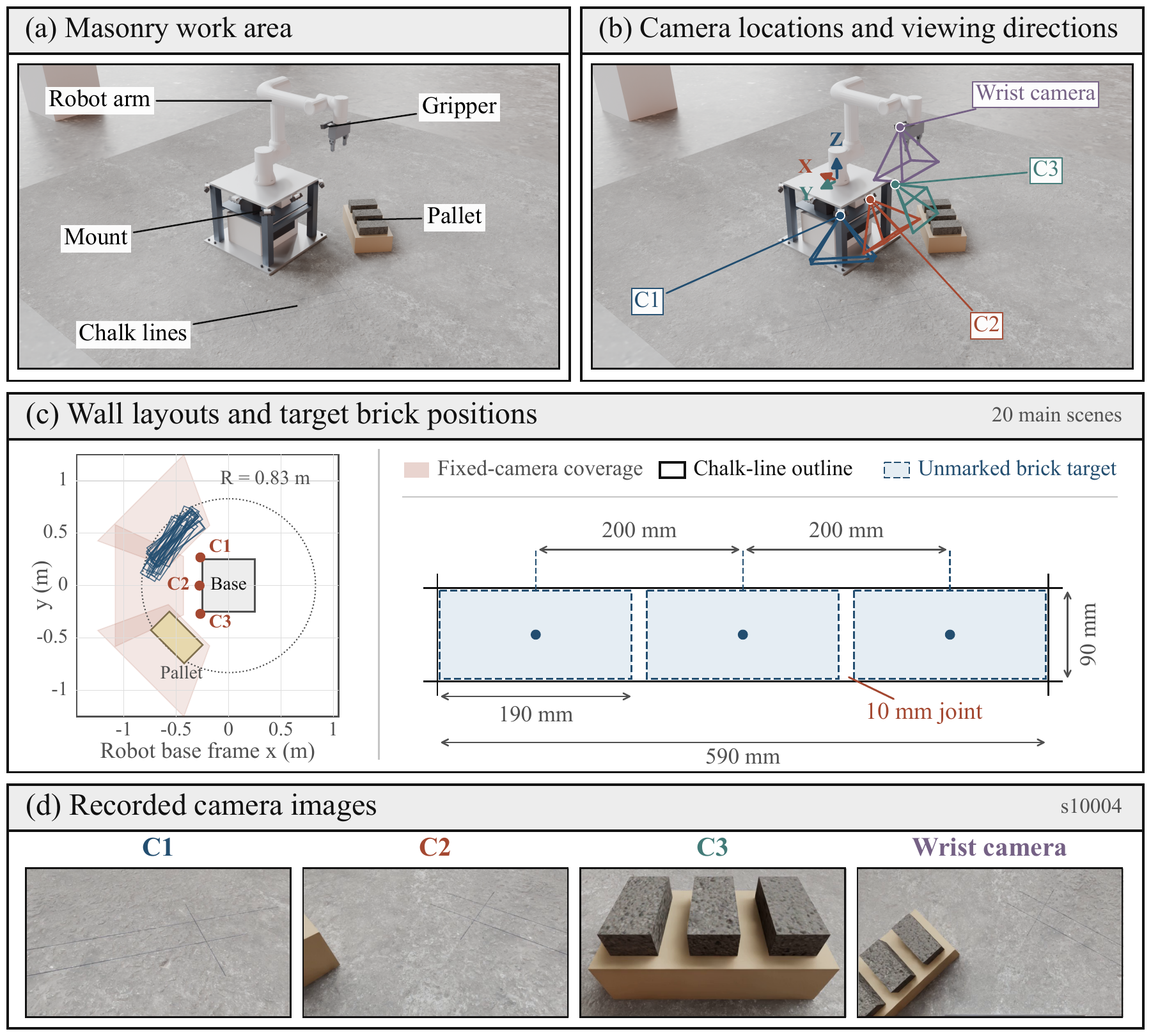}
    \caption{Masonry Dojo experimental work area and layout geometry. (a) Robot and material arrangement and (b) camera viewing frusta, reconstructed in Blender Cycles from initial Isaac Sim poses. (c) Wall outlines across the 20 main scenes (left; dotted circle denotes the 0.83~m horizontal reach limit) and target brick positions (right), where solid black lines depict the snapped chalk-line wall outline and dashed navy rectangles and centerlines depict unmarked reference brick targets. (d) Recorded initial RGB views from fixed cameras C1--C3 and the wrist camera in scene s10004.}
    \label{fig:benchmark}
\end{figure}

As the $590\times90$~mm rectangle marked on the floor moves or rotates, all three targets move with it in the robot base frame (Figure~\ref{fig:benchmark}). Their positions in the wall frame remain fixed. Each brick measures $190\times90\times57$~mm. The brick length and nominal 10~mm head joint give a 200~mm pitch. In practice, mortar levels the bricks and bonds them to the substrate~\cite{tms2022masonry}. To isolate planar accuracy, the robot placed three bricks in succession in a single row along the floor markings without mortar.

The evaluator used the recorded start corner $\mathbf{o}$ and unit vectors along the wall ($\mathbf{u}$) and across it toward the interior ($\mathbf{n}$) to compute target centers $\mathbf{c}_j$ in the robot base frame, in millimeters.
\begin{equation}
\mathbf{c}_j = \mathbf{o} + [95+200(j-1)]\mathbf{u}+45\mathbf{n},\qquad j=1,2,3.
\label{eq:slot_center}
\end{equation}
Equation~\eqref{eq:slot_center} defines the scoring reference. At evaluation, all seven systems observed the markings in camera images. They received neither target coordinates nor marks for individual slots. The benchmark did not require a controller to estimate a wall frame explicitly or implement Eq.~\eqref{eq:slot_center}.

We fixed the supply pallet and robot base and varied the wall pose within fixed-camera coverage and a horizontal reach of 0.83~m to the target centers. On the 20 shared layouts, the wall axis formed angles of $35.5^\circ$ to $67.7^\circ$ with the base $x$-axis.

\subsection{Robot and simulation environment}
\label{sec:environment}

The simulated 6-axis FAIRINO FR5 arm was mounted on a 0.45~m pedestal and equipped with a parallel Schunk WSG 50-110 gripper. Contact friction between the gripper pads and bricks held each 1.95~kg brick solely via physical contact forces (capped at 80~N per pad), so bricks could slip or tilt during grasping and transport. Three fixed cameras (C1--C3) observed the workspace from base azimuths of $135^\circ$, $180^\circ$, and $225^\circ$, and 1 wrist camera moved with the end effector. NVIDIA Isaac Sim rendered all 4 RGB images ($640 \times 360$~pixels) using ray tracing~\cite{nvidia2026rendering}. Because individual fixed cameras rarely captured the entire wall outline within a single frame, multi-view integration was required.

\subsection{Demonstrations and learned baseline policies}
\label{sec:learned_policies}

A scripted expert used ground-truth brick and target coordinates to generate 100 demonstrations (74,510 frames). All met the 5~mm criterion, with a maximum error of 0.83~mm. We trained ACT and Diffusion Policy on these demonstrations using ResNet-18 visual encoders pretrained on ImageNet. We used the same demonstrations to fine-tune three pretrained VLA models (SmolVLA, X-VLA, and $\pi_{0.5}$). All five policies shared the same scene generation and evaluation scripts. We fixed the training seed at 1000 and used no image augmentation. To fine-tune $\pi_{0.5}$ within the memory limit of a single GPU, we froze the base weights and applied low-rank adaptation (LoRA, rank 32, scaling 32) to the action expert.

Each policy used camera images and robot state to predict a sequence of end-effector target poses and gripper commands. The robot executed the commands in order. The policy then used updated images and robot state to predict the next sequence. We evaluated Diffusion Policy using its final exponential moving average (EMA) weights and the other four policies using their final checkpoints. We report the environment settings in \ref{app:env} and the training and execution settings for each policy in Table~\ref{tab:training_settings}.

\subsection{Direct LLM control}
\label{sec:llm_control}

We evaluated both multimodal LLMs with fixed weights and no masonry demonstrations. We set reasoning effort to \texttt{high} for Claude Opus~5.6 and \texttt{medium} for Claude Fable~5.2. After every 25 control calls, a new LLM session continued work on the same layout using the text history of observations and actions.

Following the prompt structure of Zhang et al.~\cite{zhang2026unexpectedrobotpolicy}, the baseline task message specified the goal, brick dimensions, nominal joint width, and the 5 and 3~mm scoring criteria. Equipment notes described floor elevation, reach, approximate camera azimuths, and precautions near contact (\ref{app:prompt}). Each observation included RGB images from three fixed cameras and one wrist camera, the end-effector pose, gripper opening, six joint angles, the pose residual from the preceding command, and the remaining step budget.

\begin{figure}[!htbp]
    \centering
    \includegraphics[width=.98\linewidth]{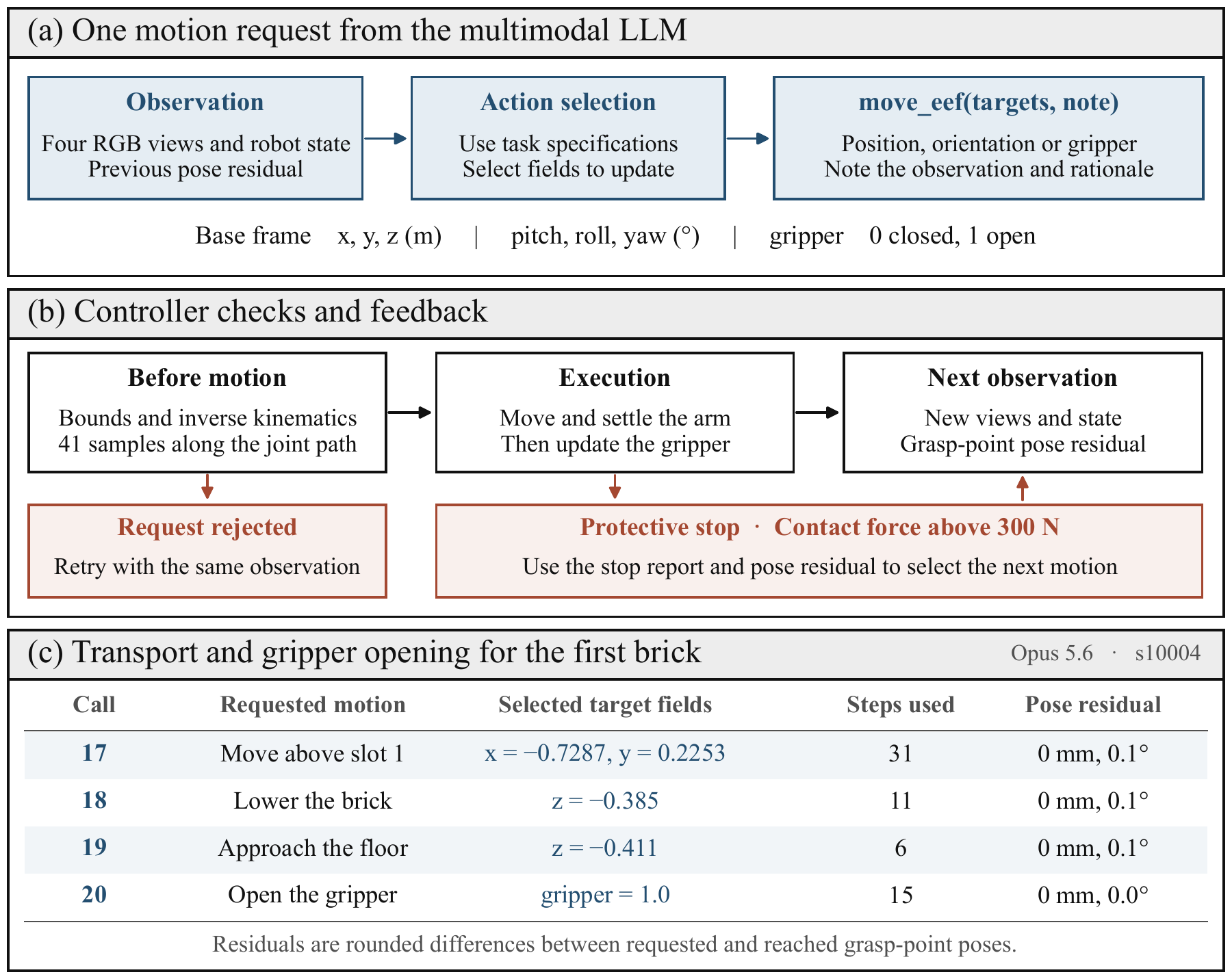}
\caption{Direct control by a multimodal large language model. (a) Inputs and requested motion. (b) Rejection before motion and protective stops during execution. Gripper-only requests skip arm path checks. (c) Four consecutive calls from simulation log s10004. Steps count elapsed environment steps between observations. Residuals are rounded to 1~mm and $0.1^\circ$.}
    \label{fig:control}
\end{figure}

The LLM estimated the position and orientation of the chalk outline from the images and could use Python to calculate target positions from visual measurements and the specified dimensions. The model requested one motion at a time with \texttt{move\_eef(targets, note)} (Figure~\ref{fig:control}a). The model specified any nonempty subset of the grasp point's absolute base-frame position (m), orientation ($^\circ$), and gripper command (0 closed, 1 open). Omitted pose components retained their observed values. An omitted gripper command retained its previous setting. The \texttt{note} recorded the observation and rationale.

The controller checked bounds and solved inverse kinematics (IK) for pose requests. At 41 points along the joint path, it checked elbow clearance from the mount and grasp-point clearance from the floor and mount. Rejected requests returned an error without motion or new images. The model retried using the same observation (Figure~\ref{fig:control}b).

When both arm and gripper commands changed, the arm moved and settled first. A protective stop during arm motion triggered by net external contact force above 300~N canceled the remaining motion and retained the previous gripper command. Feedback included new views, robot state, and position and orientation differences between requested and reached grasp-point poses. These residuals measure arm execution separately from final brick placement (Figure~\ref{fig:control}c).

The maximum episode length was 1,800 environment steps for all systems, with up to 100 control calls per LLM run. We scored the final brick positions after task completion, a \texttt{give\_up} call, or exhaustion of the run budget. We counted numerical divergence as failure.

\begin{table}[!htbp]
    \centering
    \caption{Comparison of system conditions between learned baseline policies and direct LLM control. One environment step corresponds to a 0.1~s simulation control interval; a single \texttt{move\_eef} request spans multiple steps.}
    \label{tab:control_conditions}
    \small
    \begin{tabularx}{\linewidth}{@{}>{\raggedright\arraybackslash}p{0.19\linewidth}*{2}{>{\raggedright\arraybackslash}X}@{}}
        \toprule
        Condition & Learned baselines (5 policies) & Direct LLM control (2 models) \\
        \midrule
        Masonry data & Trained or fine-tuned on 100 demonstrations generated from ground-truth coordinates & Frozen weights; 0 masonry demonstrations \\
        Inputs & 4 RGB views, 16-component robot state, and a basic task instruction for VLAs & 4 RGB views, end-effector pose, gripper opening, 6 joint angles, pose residual, remaining step budget, and task instructions with dimensions \\
        Action interface & Execute predicted end-effector poses and gripper commands in sequence & Send selected pose or gripper targets and a \texttt{note} via \texttt{move\_eef} \\
        \bottomrule
    \end{tabularx}
\end{table}
\FloatBarrier

\subsection{Evaluation metrics and error decomposition}
\label{sec:metrics}

Task progress was tracked by 2 percentages over all bricks: lifted rate (brick center elevated $>50$~mm above its initial height) and wall-area rate (brick resting on the floor within 10~mm of the 28.5~mm nominal center height and horizontally inside the wall outline expanded by 20~mm on each side). Starting from slot 1, the evaluator greedily assigned each slot the nearest unassigned floor brick within 100~mm horizontally (\ref{app:scoring}).

For each assigned brick in slot $j \in \{1, 2, 3\}$, planar center displacement from the slot center was projected into longitudinal error $e_j^\parallel$ (positive from slot 1 toward slot 3) and transverse error $e_j^\perp$ (positive to the left when facing slot 3 from slot 1), alongside rotational yaw error $|\theta_j|$ (smaller angle between the brick and slot longitudinal axes). Center placement error and center spacing error are defined as:
\begin{equation}
    E_j = \max\bigl(|e_j^\parallel|, |e_j^\perp|\bigr), \qquad
    D_k = \bigl|e_{k+1}^\parallel - e_k^\parallel\bigr| \quad (k \in \{1, 2\}).
    \label{eq:placement_error}
\end{equation}
If two bricks parallel to the wall each move 5~mm toward the other, they close the nominal 10~mm gap. We therefore used 5~mm per axis as the primary center tolerance. We also evaluated 1, 2, 3, 10, and 20~mm. A layout passed only if all three centers met the tolerance. An unfilled position counted as a miss at every tolerance.

In a post hoc analysis we applied both checks to the same final poses. The spacing check required both $D_k$ values to be at most $t$. The position check required all three $E_j$ values to be at most $t$. Layouts with all three positions filled passed both checks, spacing only, position only, or neither. Incomplete layouts failed both checks and were counted separately. We used the same unrounded final positions for all tolerances.

Projecting the rotated footprints of neighboring bricks onto the wall axis gave the longitudinal gap $w_k$ between their projections.
\begin{equation}
    w_k = \bigl(200 + e_{k+1}^\parallel - e_k^\parallel\bigr) - \frac{190}{2}\bigl(\cos\theta_k + \cos\theta_{k+1}\bigr) - \frac{90}{2}\bigl(|\sin\theta_k| + |\sin\theta_{k+1}|\bigr).
    \label{eq:head_joint}
\end{equation}
We compared $w_k-10$ with the TMS~602-22 head-joint thickness tolerance of $-6.4$ to $+9.5$~mm~\cite{tms2022masonry}. This range served only as a geometric reference in the absence of mortar. For each brick we also measured the greatest perpendicular distance by which any corner extended beyond the wall outline.

When all three positions were filled, we fitted a line by least squares to the transverse offsets $v_j=e_j^\perp$ at nominal positions $x_j\in\{-200,0,200\}$~mm.
\begin{equation}
    v_j \approx \bar{v} + \tan(\Delta\phi)\,x_j, \qquad
    r_v = \max_{j \in \{1,2,3\}} \bigl|v_j - \bigl(\bar{v} + \tan(\Delta\phi)\,x_j\bigr)\bigr|.
    \label{eq:line_fit}
\end{equation}
Here $\bar v$ is the mean transverse offset, $\Delta\phi=\arctan((v_3-v_1)/400)$ describes the angle of the fitted line relative to the wall, and $r_v$ is the largest transverse deviation from that line.

\subsection{Evaluation design}
\label{sec:protocol}

For RQ1 and RQ2, we analyzed 140 runs, one per system on each of 20 layouts shared by all seven systems (s10000--s10019, Table~\ref{tab:control_conditions}). For RQ1 we counted individual bricks and complete layouts within tolerance for each LLM without masonry demonstrations. For RQ2 we compared individual position errors and layout success rates between the two LLMs and five demonstration-trained policies. We classified layouts by the number of positions within 5~mm (0--3) and examined adjacent center spacings. For Opus and Diffusion Policy, we compared the number of positions filled on layouts with and without protective stops. For Opus, we also traced the commands from each stop notification to the next gripper closure. Slot indices indicate spatial order, not placement order.

For a post hoc comparison of final errors, we selected the system with the most bricks within 5~mm in each group, Opus and Diffusion Policy. We summed the three final center errors ($E_1+E_2+E_3$) on each layout where both systems filled all three positions. We report the median of these sums for each system over the same layouts. The primary success rates include all 20 layouts, including incomplete ones.

For RQ3 we conducted a post hoc analysis of observation and placement by Opus, which had the highest success rate on the shared layouts. On all 20 shared layouts, the three targets lay on the $y>0$ side of the robot base frame and the pallet on the $y<0$ side (Figure~\ref{fig:benchmark}c). Before the first request to reduce gripper opening in each run, we counted accepted motions ending with the grasp point at $y>0$. This measure indicates whether the end effector carrying the wrist camera moved to the side of the markings before grasping. For s10004, the layout used to compare all seven systems visually, we also compared the observation record, estimated wall orientation, requested coordinates, and final positions. On s10008, where Fable filled all positions but missed the 5~mm criterion, we compared the wall orientations recorded by both LLMs with the simulator reference in the robot base frame and calculated the difference in transverse displacement between the outermost bricks.

We compared the baseline prompt and four variants for Opus~5.6 on the same 20 additional layouts (s10100--s10119, \ref{app:prompt}, \ref{app:sensitivity}). We computed the maximum of the three position errors on each layout, $E_{\max}=\max_j E_j$, and counted layouts where each variant yielded a smaller or larger maximum than the baseline on the same layout.

\FloatBarrier
\Needspace{9\baselineskip}
\section{Results}
\label{sec:results}

\subsection{Brick placement accuracy without masonry demonstrations (RQ1)}
\label{sec:res_rq1_rq2}
We used the same instructions across 20 layouts without providing masonry demonstrations or individual target coordinates. Opus~5.6 placed all three brick centers within 5~mm of their targets along both wall axes on 20 layouts (100\%) and Fable~5.2 on 18 (90\%). Of the 60 individual bricks, 60 met this criterion for Opus and 55 for Fable.

The median number of control calls per layout was 43 for Opus and 60.5 for Fable. Mean output token counts per layout were 58,000 and 109,600, respectively (\ref{app:scoring}).

\FloatBarrier

\subsection{Direct LLM control and policies trained on demonstrations (RQ2)}
\label{sec:comparison}
None of the five policies trained on demonstrations placed all three bricks within 5~mm on any of the 20 layouts (Table~\ref{tab:progress}). Diffusion Policy and X-VLA each lifted all 60 bricks and placed 14 and one, respectively, within tolerance. The other three policies placed none within tolerance.

\begin{figure}[!htbp]
    \centering
    \includegraphics[width=\linewidth]{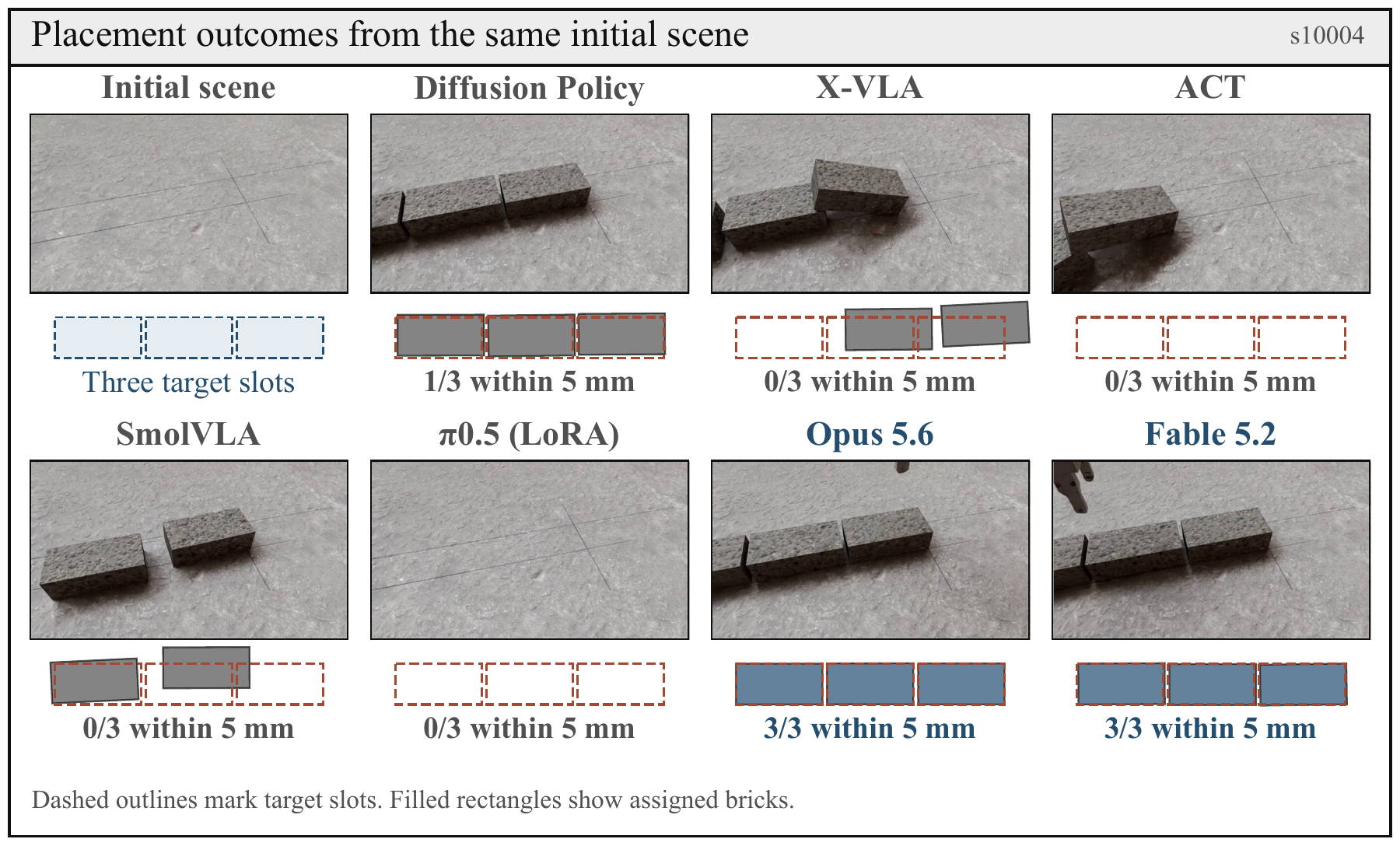}
    \caption{Final brick placement outcomes for all 7 models on identical scene s10004 under shared simulation settings. Each panel pairs the final fixed-camera C1 image with a plan view reconstructed from evaluation records; dashed outlines mark target slots.}
    \label{fig:cases}
\end{figure}

Diffusion Policy filled two positions on 12 layouts and all three on eight. Protective stops occurred on nine layouts, all of which had only two positions filled. Opus filled all three positions on all 20 layouts, including the three with protective stops. On all eight shared complete layouts, Opus had a smaller sum of final placement errors. The median sum was 2.71~mm for Opus and 19.65~mm for Diffusion Policy. Figure~\ref{fig:cases} shows layout s10004. Individual errors and protective stops appear in \ref{app:diagnostics}.

\begin{table}[!htbp]
\centering
\caption{Results on 20 shared layouts. Lift (rise above 50~mm) and assignment to a slot at the final pose are independent checks. The last four columns classify the 20 layouts by the number of final centers within 5~mm on both axes.}
\label{tab:progress}
\small
\setlength{\tabcolsep}{2pt}
\begin{tabular*}{\linewidth}{@{\extracolsep{\fill}}lrrrr*{4}{w{c}{.059\linewidth}}@{}}
\toprule
& \multicolumn{3}{c}{Bricks (60)} & \multicolumn{5}{c}{Layouts (20)} \\
\cmidrule(lr){2-4}\cmidrule(l){5-9}
System & Lifted & Assigned & Passed & All assigned & \multicolumn{4}{c}{Targets within 5~mm} \\
\cmidrule(l){6-9}
& & & & & 0 & 1 & 2 & 3 \\
\midrule
Diffusion Policy & 60 & 48 & 14 & 8 & 10 & 6 & 4 & 0 \\
X-VLA & 60 & 39 & 1 & 3 & 19 & 1 & 0 & 0 \\
ACT & 39 & 14 & 0 & 1 & 20 & 0 & 0 & 0 \\
SmolVLA & 39 & 29 & 0 & 1 & 20 & 0 & 0 & 0 \\
$\pi_{0.5}$ (LoRA) & 2 & 1 & 0 & 0 & 20 & 0 & 0 & 0 \\
Opus~5.6 & 60 & 60 & 60 & 20 & 0 & 0 & 0 & 20 \\
Fable~5.2 & 57 & 59 & 55 & 19 & 1 & 1 & 0 & 18 \\
\bottomrule
\end{tabular*}
\end{table}

\FloatBarrier

\subsection{Chalk-line observations by Opus and placement accuracy by prompt (RQ3)}
\label{sec:rq3}
On 19 of the 20 shared layouts, Opus moved the end effector to the side of the markings before first requesting a reduction in gripper opening. The median number of preceding motions ending at $y>0$ was three per layout (range 0--5). On the three layouts with protective stops (s10000, s10001, and s10017), Opus raised the end effector immediately after the stop notification and shifted it horizontally before closing the gripper again.

\begin{figure}[!htbp]
    \centering
    \includegraphics[width=\linewidth]{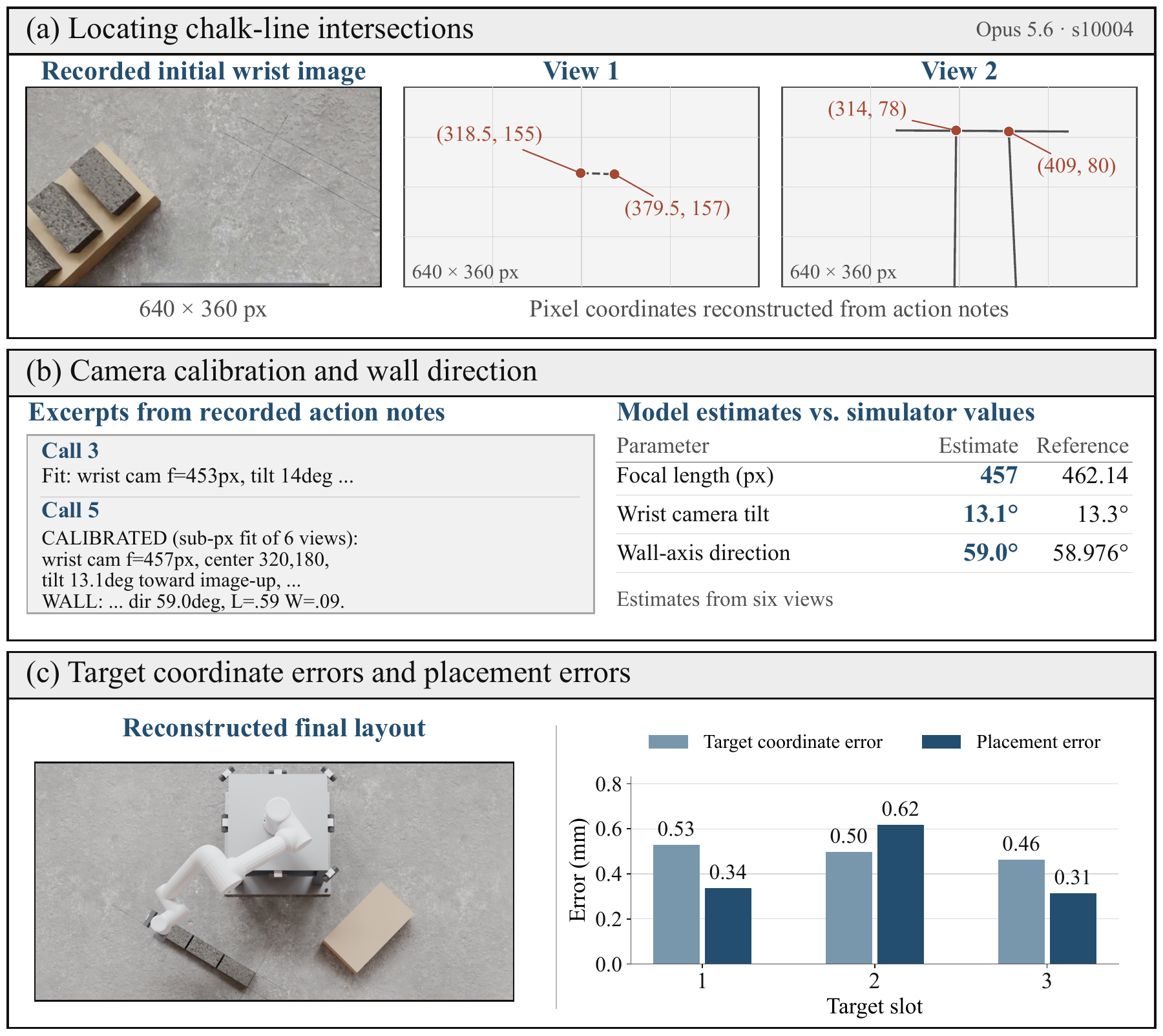}
    \caption{Action-log verification of target localization and placement by Opus~5.6 in scene s10004. (a) Initial wrist camera view and visually read pixel coordinates of chalk-line intersections reconstructed from action notes. (b) Multi-view camera calibration and wall-direction estimates compared against hidden simulator values ($f$: focal length in px; $L, W$: wall length and width in m). (c) Reconstructed final layout and comparison of requested target coordinate error versus final brick placement error per slot.}
    \label{fig:trace}
\end{figure}

Figure~\ref{fig:trace} shows the observations and placements recorded for Opus on layout s10004. Opus read the image coordinates of chalk-line intersections from the initial view and five subsequent wrist camera views and fitted a pinhole model in Python. Its estimate of wall orientation was $59.0^\circ$ and the simulator value was $58.976^\circ$. Before the first grasp, Opus specified all three targets with errors of 0.46--0.53~mm. Final brick center errors ranged from 0.31 to 0.62~mm. After the first lift, Opus reported slippage and returned the brick to the pallet. It then grasped the brick again and requested successive lifts of 15 and 50~mm. It requested the same sequence for the other two bricks. For the last brick, the controller rejected a descent because it predicted contact between the elbow and the mount. Opus kept the horizontal coordinates and orientation unchanged and opened the gripper 4~mm above the initially requested height.

Across the baseline instruction and four variants tested on 20 separate layouts, 19--20 layouts met the 5~mm criterion and 16--19 met the 3~mm criterion per condition (Table~\ref{tab:prompt_main}). Median position error per brick ranged from 0.95 to 1.37~mm (Table~\ref{tab:prompt-ablation}), and the median maximum error per layout ranged from 1.31 to 1.86~mm. The layouts outside the 3~mm tolerance were s10106 and s10115 under the baseline instruction and s10110 and s10112 under the detailed procedure.

\begin{table}[!htbp]
\centering
\caption{Opus~5.6 results for five prompts evaluated on the same 20 layouts. A layout passed when all three bricks met tolerance. The last two columns compare maximum error with the baseline on the same layout.}
\label{tab:prompt_main}
\small
\setlength{\tabcolsep}{4pt}
\begin{tabular*}{\linewidth}{@{\extracolsep{\fill}}lrrrrr@{}}
\toprule
& \multicolumn{2}{c}{Layouts passing} & \multicolumn{1}{c}{$E_{\max}$} & \multicolumn{2}{c}{$E_{\max}$ vs.\ baseline} \\
\cmidrule(lr){2-3}\cmidrule(l){5-6}
Prompt & 5~mm & 3~mm & Median (mm) & Lower & Higher \\
\midrule
Baseline & 20 & 18 & 1.31 & --- & --- \\
No dimensions, joint or scoring & 19 & 16 & 1.86 & 5 & 15 \\
Shorter equipment notes & 20 & 17 & 1.69 & 7 & 13 \\
Handling rules & 20 & 19 & 1.58 & 8 & 12 \\
Rules, procedure and formula & 20 & 18 & 1.56 & 9 & 11 \\
\bottomrule
\end{tabular*}
\end{table}
\FloatBarrier

\subsection{Brick positions and spacing between adjacent centers}
\label{sec:checks}
All three positions and both center spacings met the 5~mm tolerance on 20 layouts for Opus and 15 for Fable (Table~\ref{tab:agreement}). On three additional Fable layouts, all three positions met tolerance and one spacing exceeded it. The spacing error in s10002 was 5.0008~mm. Both spacings met tolerance while at least one position fell outside it on four layouts for Diffusion Policy and one each for X-VLA and SmolVLA.

\begin{figure}[!htbp]
\centering
\includegraphics[width=\linewidth]{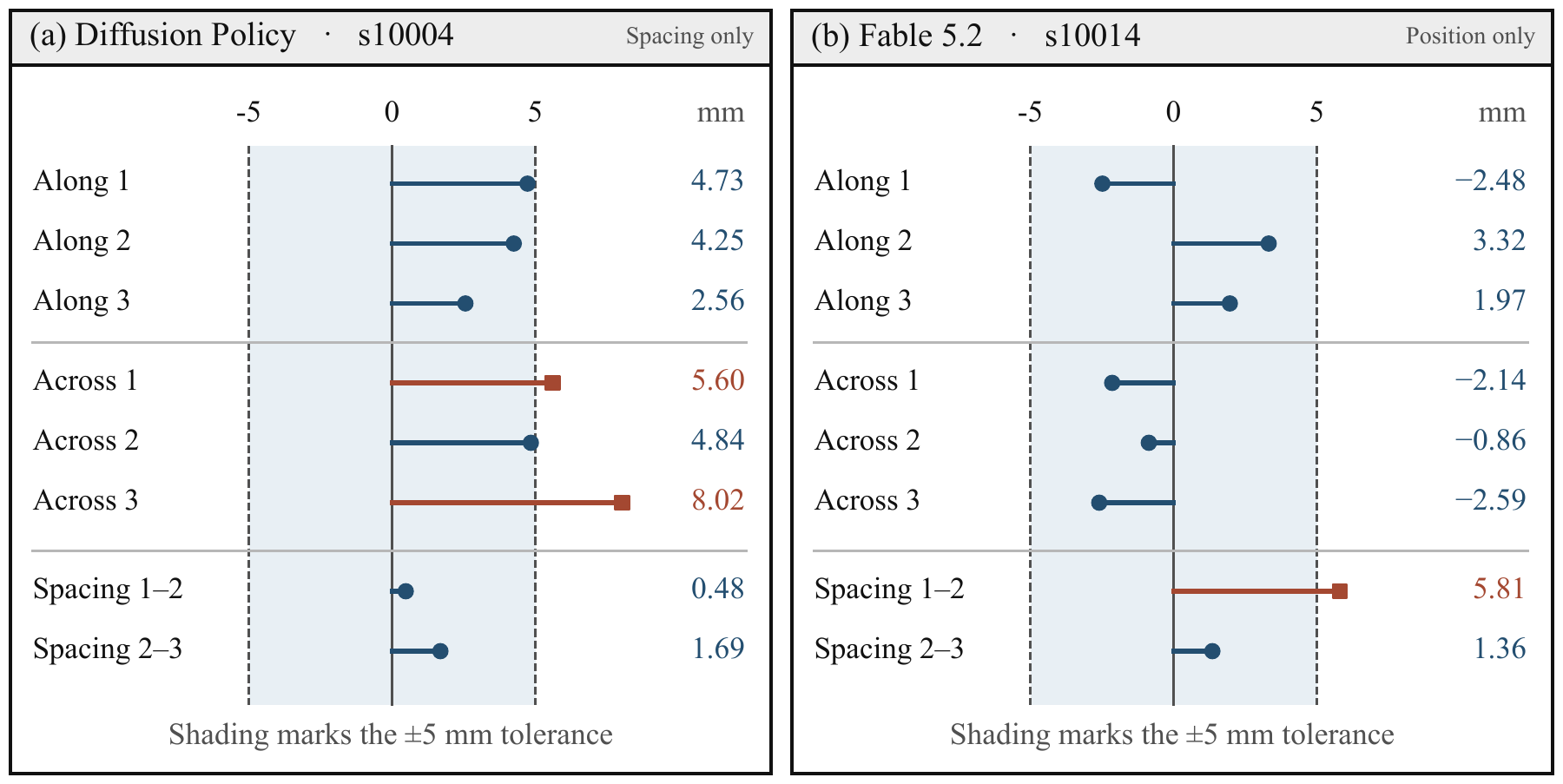}
\caption{Two simulated layouts for which the checks disagreed. The first six rows give signed offsets for each slot along and across the wall. The last two give absolute spacing errors. Circles fall within tolerance and squares exceed it. Values are shown to two decimal places.}
\label{fig:diagnostic}
\end{figure}

\Needspace{5\baselineskip}
On s10019, the longitudinal offsets for Diffusion Policy were $+13.41$, $+12.99$, and $+12.51$~mm, with spacing errors of 0.42 and 0.48~mm. On s10004, the two spacing errors for Diffusion Policy were 0.48 and 1.69~mm. The transverse offsets of the first and third brick centers were $+5.60$ and $+8.02$~mm, respectively (Figure~\ref{fig:diagnostic}a). On layout s10014, the longitudinal offsets of the first two centers for Fable were $-2.484$ and $+3.321$~mm, respectively. The spacing error between these centers was 5.805~mm (Figure~\ref{fig:diagnostic}b).

\begin{table}[!htbp]
\centering
\caption{Outcomes of checking both spacings and all three positions at 5~mm. Each row sums to 20. The first four counts include only layouts with three assigned bricks.}
\label{tab:agreement}
\small
\setlength{\tabcolsep}{3pt}
\begin{tabular*}{\linewidth}{@{\extracolsep{\fill}}lrrrrr@{}}
\toprule
System & Both & Spacing only & Position only & Neither & Incomplete \\
\midrule
Diffusion Policy & 0 & 4 & 0 & 4 & 12 \\
X-VLA & 0 & 1 & 0 & 2 & 17 \\
ACT & 0 & 0 & 0 & 1 & 19 \\
SmolVLA & 0 & 1 & 0 & 0 & 19 \\
$\pi_{0.5}$ (LoRA) & 0 & 0 & 0 & 0 & 20 \\
Opus~5.6 & 20 & 0 & 0 & 0 & 0 \\
Fable~5.2 & 15 & 0 & 3 & 1 & 1 \\
\bottomrule
\end{tabular*}
\end{table}

\FloatBarrier

\Needspace{9\baselineskip}
\subsection{Layout success by tolerance and direction of error}
\label{sec:res_scale}
When we rescored the same final positions at 3~mm, all three bricks met tolerance on 18 layouts for Opus and 10 for Fable (Table~\ref{tab:tolerance}). Both Opus layouts that passed at 5~mm and failed at 3~mm exceeded the tighter tolerance only along the wall. Of the eight such Fable layouts, six exceeded tolerance only along the wall and two only across it. At 1~mm, Opus met tolerance at 33 of 60 positions and Fable at 13. All three positions met tolerance on five layouts for Opus and one for Fable.

\begin{table}[!htbp]
\centering
\caption{Number of layouts on which all three centers met the position tolerance. Each system was scored on the same 20 layouts.}
\label{tab:tolerance}
\small
\setlength{\tabcolsep}{3pt}
\begin{tabular*}{\linewidth}{@{\extracolsep{\fill}}lrrrrrr@{}}
\toprule
System & 1~mm & 2~mm & 3~mm & 5~mm & 10~mm & 20~mm \\
\midrule
Diffusion Policy & 0 & 0 & 0 & 0 & 5 & 7 \\
X-VLA & 0 & 0 & 0 & 0 & 0 & 0 \\
ACT & 0 & 0 & 0 & 0 & 0 & 0 \\
SmolVLA & 0 & 0 & 0 & 0 & 0 & 0 \\
$\pi_{0.5}$ (LoRA) & 0 & 0 & 0 & 0 & 0 & 0 \\
Opus~5.6 & 5 & 14 & 18 & 20 & 20 & 20 \\
Fable~5.2 & 1 & 4 & 10 & 18 & 18 & 19 \\
\bottomrule
\end{tabular*}
\end{table}

On s10008, the wall orientation in the robot base frame was $46.223^\circ$. Opus recorded an estimate of $46.1^\circ$ before the first grasp, and the maximum position error across the three bricks was 1.25~mm. Fable set the three targets along a direction of $45^\circ$. Its final transverse displacements were $-10.37$, $-14.22$, and $-18.85$~mm, and the layout passed only at 20~mm. On s10015, Fable left one position empty after 24 protective stops.

\FloatBarrier
\section{Discussion}
\subsection{Observation planning and motion generation by the LLM}
One factor that may have contributed to accurate placement without masonry demonstrations was the ability of the LLM to plan how to observe the site before picking up a brick. As a wall moves and rotates, the portion of its outline visible from a given camera pose changes. On 19 of 20 layouts, Opus moved the wrist camera toward the markings before attempting the first grasp. On s10004, it located the approximate ends of the wall in the initial image, approached one end, moved to the other, and varied the viewing height and angle (Figure~\ref{fig:trace}). Planning observations as part of the task allowed Opus to seek viewpoints that exposed the features needed to locate each wall.

The ability to write code helped Opus translate observations from several viewpoints into targets with millimeter accuracy. Opus identified the same chalk-line intersections across images, read their pixel coordinates, and wrote Python code to estimate the wall position and orientation from these coordinates and the corresponding wrist poses. It then applied the brick dimensions and joint width to determine three placement targets and specified the end-effector position and orientation for each transfer. On s10004, all three target coordinates were within 0.53~mm of their design positions. By combining observation planning with geometric computation, Opus had established precise targets before grasping the first brick.

The outcome of one motion also informed how Opus handled subsequent bricks. On the same layout, Opus interpreted a change in the wrist image after the first lift as evidence that the brick had slipped in the gripper. It returned the brick to the pallet, grasped it again, and lifted it 15~mm to check the grasp before raising it another 50~mm. Opus used this procedure from the outset for both subsequent bricks. The ability to revise a procedure in response to a problem encountered on the first attempt could be particularly useful in construction tasks that repeat the same manipulation over multiple components.

Demonstration-based policies also adjust subsequent motions in response to new observations~\cite{chi2023diffusion}. A strength of direct LLM control in this study was that a single model interpreted the construction instruction, planned observations, wrote code for geometric calculations, and revised the handling procedure in response to execution feedback. By combining these capabilities, Opus maintained precision under the same instruction as the wall position and orientation varied. On sites where demonstrating robot motions for each layout would be impractical, an operator could specify the construction requirements and let the robot devise a procedure suited to the local conditions.

\subsection{Spatial reasoning and coordinate verification across successive placements}
Diffusion Policy and X-VLA lifted all 60 bricks from the fixed pallet, yet only 14 and one, respectively, were within 5~mm of their targets (Table~\ref{tab:progress}). On four of the eight layouts where Diffusion Policy filled all positions, both center spacings met the tolerance (Table~\ref{tab:agreement}). On s10019, for example, the spacing errors were only 0.42 and 0.48~mm, although all three centers shifted approximately 13~mm in the same direction along the wall. This pattern suggests that a policy can reproduce the spacing repeated in demonstrations while struggling to locate the chalk outline in each image and align the three targets with it. The 100 demonstrations used here were insufficient for the trained policies to apply this spatial relationship consistently.

Both LLMs followed the instruction to place three bricks at the specified spacing inside the chalk outline on most layouts. Tightening the tolerance from 5 to 3~mm reduced layout success from 100\% to 90\% for Opus and from 90\% to 50\% for Fable (Table~\ref{tab:tolerance}). Comparing the execution records for the same layout offers a clue to this difference. On s10008, Fable used an overhead view to correct the first brick and noted that the markings might deviate slightly from $45^\circ$. It nevertheless used $45^\circ$ to define the three targets. Before the first grasp, Opus refined its estimate of wall orientation using intersections observed from several viewpoints. Its estimate of $46.1^\circ$ was close to the reference of $46.223^\circ$.

Across the 400~mm between the outermost targets, the angular discrepancy alone predicts a difference in transverse displacement of $400\sin(1.223^\circ)\approx8.54$~mm, close to the observed 8.48~mm. The angular discrepancy alone does not account for the 10.37~mm offset already present at the first position. Both the origin and the orientation of the estimated wall frame therefore warrant verification. Fable inspected the completed row and adjusted a joint, yet the mean transverse offset remained 14.48~mm (Table~\ref{tab:error-decomposition}). Both models appeared to understand the sequence of operations and the joint requirements for this task. The case points to a specific need for future models to judge whether the estimated reference coordinates are reliable enough to use. When observations disagree, a robot could revisit a reference point from another viewpoint and estimate whether the discrepancy would cause a placement to exceed tolerance before deciding to proceed.

The policies also differed in their ability to continue after unexpected contact. Protective stops occurred on nine of the 12 layouts where Diffusion Policy filled only two positions. On all three layouts where Opus encountered a protective stop, it raised the end effector, adjusted its horizontal position, and attempted the grasp again. All three centers subsequently met the tolerance in each case. On s10004, when the controller predicted interference, Opus adjusted only the release height while retaining the horizontal target and gripper orientation (Figure~\ref{fig:trace}). Keeping the installation target explicit allows the robot to revise the motion when an earlier action has an unexpected outcome.

By extending the assessment of task progress in RoboDojo, Masonry Dojo revealed differences between models even after they had lifted the bricks and filled all three positions. Whereas the entire row placed by Diffusion Policy shifted on s10019, Fable placed each center within tolerance on s10014 but widened a joint because adjacent centers shifted in opposite directions (Figure~\ref{fig:diagnostic}b). This distinction helps identify whether a policy needs better estimation of the site reference or finer alignment of individual components. Tile laying, interior panel installation, and reinforcement placement can also require a robot to reconcile site references with component spacing and adjust the work sequence around installed components. LLMs could support these tasks by reasoning about local conditions and deciding when to obtain another observation or revise a motion.

\subsection{Robustness to prompt variations}
Opus maintained high precision when we omitted construction dimensions and scoring criteria, shortened equipment notes, or added handling rules and procedures. Success at 5~mm ranged from 95\% to 100\% (Table~\ref{tab:prompt_main}). Such high success rates could conceal differences within tolerance. However, median position errors for individual bricks also fell within a narrow range of 0.95--1.37~mm (Table~\ref{tab:prompt-ablation}). Even when considering only the largest error on each layout, the median remained below 2~mm in every condition. With the work area marked, Opus could reliably generate precise motions without a prescribed observation sequence or coordinate formula.

Omitting construction dimensions and scoring criteria together increased the maximum error on 15 of 20 layouts. The median maximum error rose only modestly, from 1.31 to 1.86~mm, and only one layout fell outside the 5~mm tolerance. At 3~mm, the baseline instruction and the detailed procedure each yielded 18 successful layouts. The two failures in each condition occurred on different layouts. Detailed guidance thus offered no consistent improvement on individual layouts. For tighter tolerances, the robot could check each brick against the markings after release and use the measured position to plan the next motion.

\subsection{Limitations and future work}
The simulated task covers one part of masonry construction, the placement of three bricks in the first course without mortar. We fixed the camera mounts and pallet position, used a single training seed for the demonstration-based policies, and conducted one run per layout and condition. These results have limited applicability to the full masonry process and to performance on physical sites. In longer walls, we plan to record brick positions immediately after each placement to distinguish initial errors in the estimated coordinates from errors that accumulate during execution. We will also examine how to maintain alignment as subsequent courses obscure the chalk lines and evaluate the effects of worn markings and mortar settlement with a physical robot.

Eliminating task demonstrations still leaves the cost of inference during execution. The two approaches used different inputs and action interfaces (Table~\ref{tab:control_conditions}). We could not determine the exact parameter counts or server resources used by the commercial LLMs. With a median of 43 control calls per layout, Opus required repeated image transfers and inference requests that could make execution more expensive than running a policy locally. Execution time and availability also depend on network speed and access to Anthropic's service. Whether the reduction in preparation effort lowers the total cost of automation remains an open question.

We plan to collect records of why the robot selected particular viewpoints, the code and outputs used to compute coordinates, and the motion adjustments made in response to unexpected outcomes. We will use these records to train smaller models that can run locally on site. In particular, we aim to improve their ability to check estimated positions against observations from other viewpoints and decide when to repeat a calculation or obtain another view. On more complex tasks, we will compare placement accuracy, responses to unexpected events, latency, and cost per task.
\Needspace{24\baselineskip}
\section{Conclusions}
We used masonry to investigate whether construction robots can interpret information marked on site and place successive components accurately without task demonstrations. In Masonry Dojo, built in NVIDIA Isaac Sim, Opus placed all three brick centers within 5~mm along both wall axes on 20 of 20 layouts and Fable did so on 18. None of the five policies trained or fine-tuned on 100 expert demonstrations met this criterion on any layout.

Opus selected viewpoints and wrote Python code to compute placement targets from the chalk lines. In one case, it also revised the lifting procedure for subsequent bricks after checking its grasp on the first brick. Across the baseline instruction and four prompt variants tested on 20 separate layouts, success at 5~mm ranged from 95\% to 100\%, and the median maximum position error per layout remained below 2~mm in every condition. Opus could place three bricks accurately in succession without a prescribed observation sequence or coordinate formula.

By evaluating both center spacing and position relative to the chalk lines, Masonry Dojo identified cases where accurate spacing concealed a displacement of the entire wall. For tasks that require inferring multiple installation locations from site markings, LLMs could enable precision construction without task demonstrations by planning observations and calculations and adapting motions to unexpected conditions. Extending this approach to more complex tasks will require checking during execution whether estimated reference coordinates are accurate enough to meet the construction tolerance.
\FloatBarrier

\begingroup
\linespread{1.00}\selectfont
\section*{Acknowledgements}
This work was supported by the National Research Foundation of Korea grant funded by the Ministry of Science and ICT of the Republic of Korea [grant number \mbox{RS-2024-00457308}].

\section*{Declaration of generative AI and AI-assisted technologies in the manuscript preparation process}
During the preparation of this work, the authors used Claude by Anthropic and Codex by OpenAI to improve the organisation, language, and readability of the manuscript. After using these tools, the authors reviewed and edited the content as needed and take full responsibility for the content of the published article.
\endgroup

\clearpage
\begingroup
\small
\linespread{1.00}\selectfont
\setlength{\bibsep}{2pt plus 0.5pt minus 0.5pt}

\endgroup

\clearpage
\newgeometry{margin=24mm,footskip=26pt}
\setcounter{section}{0}
\setcounter{table}{0}
\renewcommand{\thesection}{Appendix~S\arabic{section}}
\renewcommand{\thetable}{S\arabic{table}}
\renewcommand{\theHsection}{appendix.\arabic{section}}
\renewcommand{\theHtable}{appendix.\arabic{table}}
\small
\setlength{\parindent}{0pt}\setlength{\parskip}{5pt}
\setlength{\textfloatsep}{9pt}\setlength{\intextsep}{9pt}
\renewcommand{\arraystretch}{1.15}
\newcommand{\topic}[1]{\par\medskip\textbf{#1}\par\nopagebreak}
\newcommand{\promptsize}{\fontsize{8.2}{9.0}\selectfont}
\linespread{1.08}\selectfont\raggedbottom
\section{Simulation settings and scene selection}
\label{app:env}

Masonry Dojo used NVIDIA Isaac Sim 6.1.0.0 and Isaac Lab 20.0.0. The robot arm and gripper models originated from FAIR-INNOVATION and RoboTwin 2.0, respectively. All 4 cameras shared identical resolution and intrinsic parameters. Focal length determines image scale, and the principal point marks the intersection of the optical axis with the image plane. Table~\ref{tab:env} lists simulator camera placements; the large language models (LLMs) received only approximate viewing azimuths without exact calibration parameters.

\begin{table}[!htbp]
\centering
\caption{Robot, workspace, and camera parameters\ifnum\value{figure}>0 in Figure~\ref{fig:benchmark}\fi. Positions are expressed in the robot base frame for fixed cameras C1--C3 and the tool-mount frame for the wrist camera. Azimuth is measured from the base $+x$-axis toward the $+y$-axis.}
\label{tab:env}
\small
\begin{tabularx}{\linewidth}{@{}p{.34\linewidth}X@{}}
\toprule
Parameter & Setting \\
\midrule
Arm and gripper & FAIRINO FR5 v6, Schunk WSG 50-110 \\
Mount height and pallet size & 450~mm, $450\times250\times120$~mm \\
Brick dimensions and mass & $190\times90\times57$~mm, 1.95~kg \\
Target centers & 95, 295, and 495~mm along the wall and 45~mm across it from the start corner \\
Static and dynamic friction & Brick and floor 0.90, 0.81; gripper pads 1.00, 0.90 \\
Force limit per pad & 80~N \\
Physics and control rates & 120~Hz, 10~Hz \\
Image size and rate & $640\times360$ pixels, 10~Hz \\
Focal length and principal point & 462.14 pixels, $(320,180)$ pixels \\
Horizontal field of view & $69.4^\circ$ \\
\bottomrule
\end{tabularx}

\medskip
\begin{tabular*}{\linewidth}{@{\extracolsep{\fill}}lrrrl@{}}
\toprule
Camera & $x$ (m) & $y$ (m) & $z$ (m) & Orientation \\
\midrule
C1 & $-0.269$ & $+0.269$ & $-0.045$ & $135^\circ$ azimuth, $48^\circ$ downward \\
C2 & $-0.278$ & $0.000$ & $-0.045$ & $180^\circ$ azimuth, $48^\circ$ downward \\
C3 & $-0.269$ & $-0.269$ & $-0.045$ & $225^\circ$ azimuth, $48^\circ$ downward \\
Wrist & $0.000$ & $+0.085$ & $+0.044$ & $13.3^\circ$ about the tool mounting frame $x$-axis \\
\bottomrule
\end{tabular*}
\end{table}

\topic{Visibility and reachability}
Each sampled point along the outlines of the wall, pallet, and brick stack had to fall within the field of view of at least 1 fixed camera (occlusion by the arm or bricks was not checked). Each target center lay within 0.83~m horizontally of the robot base, and inverse kinematics verified feasible grasp and placement poses. Floor and brick surfaces used Poly Haven concrete textures; floor chalk lines were rendered at 0.5~mm per pixel.

\topic{Wall orientations}
Wall-axis angles relative to the robot base $x$-axis ranged from $30.6^\circ$ to $68.8^\circ$ in the 100 training scenes, $35.5^\circ$ to $67.7^\circ$ in the 20 main scenes, and $34.8^\circ$ to $66.2^\circ$ in the 20 prompt-study scenes.

\clearpage
\section{Baseline policy training and motion execution}
\label{app:training}
\linespread{1.00}\selectfont
\topic{Training data}
A random seed initializes the scene generator so every layout is reproducible. Training used 100 expert demonstrations generated from ground-truth coordinates in the same simulation environment (74,510 frames; 100/100 met the 5~mm criterion, maximum error 0.83~mm). Observations comprised 4 RGB views and 16 state values (6 joint angles, 1 gripper opening, 3 end-effector position values, and 6 orientation values). Each action specified 3 position targets, 6 orientation targets, and 1 gripper command. Table~\ref{tab:training_settings} details the 5 baseline configurations, including Action Chunking with Transformers (ACT) and $\pi_{0.5}$ with low-rank adaptation (LoRA).

\begin{table}[!htbp]
    \centering
    \caption{Training settings and final losses for the five policies trained or fine-tuned on the same 100 demonstrations (74,510 frames). Prediction/execution gives the number of action steps predicted at a time and the number executed from that sequence. Each final loss reflects the training objective of the corresponding policy.}
    \label{tab:training_settings}
    \small
    \renewcommand{\arraystretch}{1.10}
    \setlength{\tabcolsep}{3.5pt}
    \begin{tabular*}{\linewidth}{@{\extracolsep{\fill}}lrrrrrr@{}}
        \toprule
        Model & \shortstack{Training\\steps} & \shortstack{Weight\\updates} & \shortstack{Batch $\times$\\accum.} & \shortstack{Trainable\\params (M)} & \shortstack{Actions\\pred./exec.} & \shortstack{Final\\loss} \\
        \midrule
        ACT & 80,000 & 40,000 & $16\times2$ & 51.6 & 20/10 & 0.022 \\
        Diffusion Policy & 100,000 & 100,000 & $8\times1$ & 308.1 & 64/32 & 0.001 \\
        SmolVLA & 40,000 & 20,000 & $32\times2$ & 99.9 & 50/50 & 0.004 \\
        X-VLA & 20,000 & 20,000 & $8\times1$ & 879.5 & 30/30 & 0.003 \\
        $\pi_{0.5}$ (LoRA) & 30,000 & 30,000 & $8\times1$ & 2.7 & 50/50 & -- \\
        \bottomrule
    \end{tabular*}
    \par\smallskip
    \begin{tabular*}{\linewidth}{@{\extracolsep{\fill}}lllrrrr@{}}
        \toprule
        Model & \shortstack[l]{Evaluated\\checkpoint} & Optimizer & \shortstack{Peak\\LR} & \shortstack{Warmup\\steps} & \shortstack{Weight\\decay} & \shortstack{Grad.\\clip} \\
        \midrule
        ACT & Final & AdamW & $10^{-5}$ & 0 & $10^{-4}$ & 10 \\
        Diffusion Policy & Final EMA & Adam & $10^{-4}$ & 500 & $10^{-6}$ & 10 \\
        SmolVLA & Final & AdamW & $10^{-4}$ & 1,000 & $10^{-10}$ & 10 \\
        X-VLA & Final & AdamW & $10^{-4}$ & 1,000 & $10^{-4}$ & 10 \\
        $\pi_{0.5}$ (LoRA) & Final (merged) & AdamW & $2.5\times10^{-5}$ & 1,000 & $10^{-2}$ & 1 \\
        \bottomrule
    \end{tabular*}
\end{table}

\topic{Trainable weights and evaluation checkpoints}
We trained each policy on a single GPU. ACT and Diffusion Policy used ResNet-18 encoders pretrained on ImageNet. Diffusion Policy used a separate visual encoder for each camera and retained the batch normalization layers in each encoder. For SmolVLA, we froze the vision--language model and trained the action expert and the robot state projection layer. We fine-tuned the full X-VLA model, including the soft prompts. For $\pi_{0.5}$, we merged the LoRA adapters into the action expert before evaluation. We evaluated Diffusion Policy with its final exponential moving average (EMA) weights and the other four policies with their final checkpoints.

\topic{Control and protective stops}
The controller checked inverse kinematics and 41 joint-path samples for LLM pose requests. Net external force above 300~N at the wrist and gripper generated a stop signal. To back out of contact when starting from a stop, the arm could continue through two consecutive signals and halted on the third. A stop during arm motion canceled a pending gripper change. A signal during the gripper phase occurred after the command was sent and did not establish whether the fingers moved.

\clearpage
\linespread{1.05}\selectfont
\section{Placement accuracy across tolerances and execution costs}
\label{app:scoring}
\topic{Evaluation scenes and scoring}
Scene identifiers encode layout seeds. For example, s10004 denotes seed 10004. Lifted bricks exceeded initial height by $>50$~mm; floor bricks lay within 10~mm of the 28.5~mm reference height; wall-area bricks additionally lay horizontally within the wall outline expanded by 20~mm per side. Slot assignment proceeded sequentially from slot 1 using the nearest unassigned floor brick within 100~mm horizontally. Unfilled slots and incomplete pairs remained in all rate denominators.

\begin{table}[!htbp]
    \centering
    \caption{Multi-threshold slot placement rates (\%) and complete-scene success counts across 1, 2, 3, 5, 10, and 20~mm tolerances (unrounded simulator records).}
    \label{tab:multi-thresh}
    \fontsize{8.3}{9.8}\selectfont
    \setlength{\tabcolsep}{2.8pt}
    \begin{tabular*}{\linewidth}{@{\extracolsep{\fill}}lrrrrrrrr@{}}
        \toprule
        & \multicolumn{6}{c}{Slots within tolerance (\%)} & \multicolumn{2}{c}{Complete scenes} \\
        \cmidrule(lr){2-7}\cmidrule(l){8-9}
        Model or condition (set) & 1~mm & 2~mm & 3~mm & 5~mm & 10~mm & 20~mm & 5~mm & 20~mm \\
        \midrule
        Diffusion Policy (main 20) & 3.3 & 5.0 & 13.3 & 23.3 & 56.7 & 70.0 & 0/20 & 7/20 \\
        X-VLA (main 20) & 0.0 & 0.0 & 1.7 & 1.7 & 6.7 & 25.0 & 0/20 & 0/20 \\
        ACT (main 20) & 0.0 & 0.0 & 0.0 & 0.0 & 0.0 & 1.7 & 0/20 & 0/20 \\
        SmolVLA (main 20) & 0.0 & 0.0 & 0.0 & 0.0 & 1.7 & 11.7 & 0/20 & 0/20 \\
        $\pi_{0.5}$ (LoRA) (main 20) & 0.0 & 0.0 & 0.0 & 0.0 & 0.0 & 0.0 & 0/20 & 0/20 \\
        Opus~5.6 (main 20) & 55.0 & 80.0 & 95.0 & 100.0 & 100.0 & 100.0 & 20/20 & 20/20 \\
        Fable~5.2 (main 20) & 21.7 & 51.7 & 71.7 & 91.7 & 93.3 & 98.3 & 18/20 & 19/20 \\
        \midrule
        Opus~5.6 \texttt{no\_recipe} (s10100--s10119) & 28.3 & 75.0 & 93.3 & 98.3 & 100.0 & 100.0 & 19/20 & 20/20 \\
        Opus~5.6 \texttt{no\_notes} (s10100--s10119) & 45.0 & 86.7 & 95.0 & 100.0 & 100.0 & 100.0 & 20/20 & 20/20 \\
        Opus~5.6 \texttt{base} (s10100--s10119) & 51.7 & 88.3 & 96.7 & 100.0 & 100.0 & 100.0 & 20/20 & 20/20 \\
        Opus~5.6 \texttt{handling} (s10100--s10119) & 55.0 & 86.7 & 96.7 & 100.0 & 100.0 & 100.0 & 20/20 & 20/20 \\
        Opus~5.6 \texttt{procedure} (s10100--s10119) & 41.7 & 78.3 & 93.3 & 100.0 & 100.0 & 100.0 & 20/20 & 20/20 \\
        \bottomrule
    \end{tabular*}
\end{table}

\begin{table}[!htbp]
    \centering
    \caption{Median signed longitudinal error (mm) by slot and center spacing compliance in the 20 shared main scenes (all 7 models). Negative values indicate displacement toward the wall start corner; parentheses show assigned brick counts; all 40 pairs enter spacing denominators.}
    \label{tab:slot-spacing}
\newcommand{\slotspacingrows}{%
Diffusion Policy & $+1.77$ (15) & $-2.42$ (19) & $-4.00$ (14) & 27/40 & 12/40 & 18/40 \\
X-VLA & $+4.56$ (13) & $+0.39$ (14) & $-8.44$ (12) & 17/40 & 3/40 & 5/40 \\
ACT & $+40.98$ (7) & $-9.03$ (5) & $-35.90$ (2) & 2/40 & 1/40 & 1/40 \\
SmolVLA & $-1.74$ (11) & $+15.22$ (6) & $-31.19$ (12) & 7/40 & 1/40 & 3/40 \\
$\pi_{0.5}$ (LoRA) & --- & --- & $-18.21$ (1) & 0/40 & 0/40 & 0/40 \\
\midrule
Opus 5.6 & $+0.09$ (20) & $-0.18$ (20) & $-0.20$ (20) & 40/40 & 37/40 & 40/40 \\
Fable 5.2 & $-0.05$ (19) & $+0.20$ (20) & $+1.67$ (20) & 39/40 & 33/40 & 35/40 \\
}
    \vspace{2pt}
    \fontsize{8.3}{9.8}\selectfont
    \setlength{\tabcolsep}{2.8pt}
    \begin{tabular*}{\linewidth}{@{\extracolsep{\fill}}lrrrrrr@{}}
        \toprule
        & \multicolumn{3}{c}{Longitudinal error (20 scenes per slot)} & \multicolumn{3}{c}{Center spacing error $D_k$ (40 pairs)} \\
        \cmidrule(lr){2-4}\cmidrule(l){5-7}
        Model & Slot 1 & Slot 2 & Slot 3 & Both assigned & $\leq 3$~mm & $\leq 5$~mm \\
        \midrule
        \slotspacingrows
        \bottomrule
    \end{tabular*}
\end{table}

\begin{table}[!htbp]
    \centering
    \caption{Resource usage by evaluation condition for direct LLM control. Token totals sum output, newly processed input (including cache creation), and cache-read tokens across all segments per scene.}
    \label{tab:llm-costs}
    \fontsize{8.3}{9.8}\selectfont
    \setlength{\tabcolsep}{2.8pt}
    \begin{tabular*}{\linewidth}{@{\extracolsep{\fill}}lrrrrr@{}}
        \toprule
        Model or condition (set, effort) & \shortstack[r]{Calls\\med [range]} & \shortstack[r]{Env. steps\\med [range]} & \shortstack[r]{Output tok.\\mean (total)} & \shortstack[r]{New in.\\total} & \shortstack[r]{Cache read\\total} \\
        \midrule
        Opus~5.6 (main 20, \texttt{high}) & 43.0 [28--54] & 700 [590--900] & 58.0k (1.16M) & 4.47M & 143.8M \\
        Fable~5.2 (main 20, \texttt{medium}) & 60.5 [40--90] & 850 [600--1,596] & 109.6k (2.19M) & 6.77M & 226.5M \\
        \midrule
        Opus~5.6 \texttt{no\_recipe} (20, \texttt{high}) & 43.0 [30--64] & 715 [572--998] & 59.3k (1.19M) & 4.49M & 152.7M \\
        Opus~5.6 \texttt{no\_notes} (20, \texttt{high}) & 45.0 [34--78] & 700 [579--1,200] & 70.4k (1.41M) & 5.03M & 172.5M \\
        Opus~5.6 \texttt{base} (20, \texttt{high}) & 44.5 [28--77] & 765 [500--1,676] & 66.8k (1.34M) & 4.96M & 149.5M \\
        Opus~5.6 \texttt{handling} (20, \texttt{high}) & 49.0 [31--80] & 714 [564--1,596] & 62.7k (1.25M) & 4.94M & 160.3M \\
        Opus~5.6 \texttt{procedure} (20, \texttt{high}) & 46.0 [34--70] & 800 [600--1,400] & 63.9k (1.28M) & 4.95M & 165.0M \\
        \bottomrule
    \end{tabular*}
\end{table}

\clearpage
\setlength{\parskip}{1pt}\setlength{\topsep}{2pt}\linespread{0.98}\selectfont
\section{Shared task instructions and prompt variants}
\label{app:prompt}
The baseline (\texttt{base}) system prompt and initial task message below were common to both LLMs. In the text below, RGB denotes red, green, and blue image channels; \texttt{move\_eef} sends seven-component base-frame targets and a text note; and stations 3, 4, and 5 correspond to fixed cameras C1, C2, and C3.
\par\smallskip\textbf{Baseline system prompt (\texttt{base})}\par
\begin{Verbatim}[breaklines=true,breakanywhere=true,breakindent=0pt,breaksymbolleft={},fontsize=\promptsize,baselinestretch=0.96]
You are controlling a robot embodiment named 'fr5-wsg50'.
You receive RGB camera images, the current base-frame grasp-point
state of the arm in the same 7 dimensions move_eef takes, arm joint
angles as context you cannot command, and a task instruction.
Move with move_eef by naming only the base-frame dimensions you want
to change. Cartesian targets must be estimated from RGB; no depth or
world-coordinate query is available. Respond with exactly one tool call per turn. After each motion the next observation reports how far
the grasp point ended up from what you asked for, so check it before
assuming a motion landed. Two budgets run down at once and whichever
empties first ends the episode: 100 LLM calls, one per turn, and the
environment's own step limit, reported with each observation as the
env steps remaining. A motion spends env steps in proportion to how
far it travels, so a small correction is cheap and a long reach is not.

Embodiment notes:
- Base frame: origin at the arm base, z up, metres. The arm base sits on a mount 0.45 m high; the floor is at z = -0.450.
- One 6-axis arm with a parallel gripper. It reaches about 0.92 m from the base.
- x, y, z are the grasp point between the fingertips. Orientation is in degrees from a straight-down grasp: yaw_deg turns the gripper about the vertical, pitch_deg and roll_deg tilt it. At zero orientation the fingers close along the base x axis.
- gripper: 0 is closed, 1 is open (110 mm between the fingers).
- Cameras: 'wrist' (on the gripper, looking along the tool); 'station 3' (fixed on the mount, looking outward and down at the floor toward base-frame azimuth 135 deg); 'station 4' (fixed on the mount, looking outward and down at the floor toward base-frame azimuth 180 deg); 'station 5' (fixed on the mount, looking outward and down at the floor toward base-frame azimuth 225 deg). The wrist camera moves with the gripper; when it is idle, use it to inspect the work area.
- Near contact, move in small steps and check the arrival check and the images after each one.
\end{Verbatim}
\par\smallskip\textbf{Baseline initial task message (\texttt{base})}\par
\begin{Verbatim}[breaklines=true,breakanywhere=true,breakindent=0pt,breaksymbolleft={},fontsize=\promptsize,baselinestretch=0.96]
Goal: Lay one course of bricks inside the chalk lines.

TASK RECIPE:
# Chalk-Line Bricklaying

Masonry Dojo capability dimension, Description, and
process-score ladder. The live Goal instruction is still authoritative
for instance-specific slots. The environment's reward judges the episode;
these rows are the environment's partial-credit scores, not a
substitute for official success.

## Capability dimension
Precision -- Placement of objects against layout lines marked on the floor.

## Description
Chalk lines on the floor mark where one course of a brick wall goes.
Bricks (190 x 90 x 57 mm) are on a pallet. The robot needs to find the
chalk lines, pick up the bricks, and lay them end to end inside the
lines with 10 mm joints until the course is full.

## Scoring
Counted per brick position of the course:
Lifted: a brick is lifted at least 5 cm.
In wall: a brick rests on the floor inside the chalk lines.
Placed: a brick is within 5 mm of its position (a stricter count uses 3 mm).
Success: every brick position of the course is placed within 5 mm.

Instruction: Lay one course of bricks inside the chalk lines.
Base-frame grasp-point state (metres; degrees from straight down):
x=-0.497 y=-0.102 z=0.333
pitch_deg=-0.0 roll_deg=-0.0 yaw_deg=90.0
gripper=1.00
Arm joint angles, radians, for context; not commandable:
joint1=0.000 joint2=-1.571 joint3=1.571 joint4=-1.571 joint5=-1.571 joint6=-0.000
Arrival check for the previous move_eef target: none (first turn).
Env steps remaining before the episode ends: 1800
\end{Verbatim}
\par\smallskip\textbf{Prompt ablation and augmentation rules}\par
\begin{itemize}\setlength{\itemsep}{1pt}\setlength{\parskip}{0pt}
    \item \texttt{no\_recipe}: Removed the entire \texttt{TASK RECIPE} block from the initial task message, leaving only ``Goal: Lay one course of bricks inside the chalk lines.''
    \item \texttt{no\_notes}: Retained only coordinate-frame origin, pose angle conventions, and gripper opening definitions in \texttt{Embodiment notes}, removing mount height, floor elevation ($z = -0.450$), reach limit, camera azimuth descriptions, and near-contact cautions.
    \item \texttt{handling}: Appended 7 general physical handling bullets to the \texttt{base} system prompt instructing 40~mm lift steps, naming \texttt{gripper=0} while carrying, re-grasping deeper after slip, rising above the pallet before lateral motion, using \texttt{yaw + 180} symmetry when rejected, inspecting joint angles after unexpected waypoint counts, releasing slightly higher if lowest $z$ is rejected, and adjusting a placed brick only when two views indicated a placement error.
    \item \texttt{procedure}: Appended a 5-step workflow to \texttt{handling} covering empty-gripper chalk-line measurement, pre-grasp calculation of brick centers via $\mathbf{c}_k = \mathbf{p}_0 + (0.095 + 0.200k)\mathbf{u} + 0.045\mathbf{n}$, midpoint grasping, coordinate-based placement, and two-end edge-gap inspection.
\end{itemize}

\clearpage
\section{Prompt conditions and detailed results}
\label{app:sensitivity}
We compared four Opus~5.6 variants with the baseline on 20 layouts separate from the main comparison (s10100--s10119, Tables~\ref{tab:prompt_variants} and~\ref{tab:prompt-ablation}). All 20 layouts passed at 5~mm with shortened equipment notes. When dimensions, joint width, and scoring information were removed together, 19 passed and the median of the layout maxima rose from 1.31 to 1.86~mm.

\begin{table}[!htbp]
    \centering
    \caption{Prompt conditions evaluated on 20 paired layouts (s10100--s10119) for Opus~5.6. All variants shared identical simulator code, initial observations, and tool schemas; variant descriptions appear in \ref{app:prompt}.}
    \label{tab:prompt_variants}
    \small
    \begin{tabularx}{\linewidth}{@{}>{\raggedright\arraybackslash}p{0.16\linewidth}>{\raggedright\arraybackslash}p{0.24\linewidth}>{\raggedright\arraybackslash}X@{}}
        \toprule
        Condition & Relation to \texttt{base} & Content removed or added \\
        \midrule
        \texttt{base} & Reference protocol~\cite{zhang2026unexpectedrobotpolicy} & Live 1-line goal, \texttt{TASK RECIPE} (brick dimensions, 10~mm joint, 5/3~mm scoring), and \texttt{Embodiment notes} \\
        \texttt{no\_recipe} & Ablation of \texttt{base} & Removes entire \texttt{TASK RECIPE} (dimensions, joint width, scoring); retains only the 1-line goal instruction \\
        \texttt{no\_notes} & Ablation of \texttt{base} & Removes floor elevation, reach limit, camera azimuths, and contact cautions; retains coordinate, angle, and gripper definitions \\
        \texttt{handling} & Augmentation of \texttt{base} & Appends 7 general handling rules (40~mm incremental lifts, upright carry, yaw $+ 180^\circ$ symmetry, two-view re-grasp check) \\
        \texttt{procedure} & Augmentation of \texttt{handling} & Appends a 5-step measurement-to-placement workflow and the analytical center formula $\mathbf{c}_k = \mathbf{p}_0 + (0.095 + 0.200k)\mathbf{u} + 0.045\mathbf{n}$ \\
        \bottomrule
    \end{tabularx}
\end{table}

\begin{table}[!htbp]
    \centering
    \caption{Opus~5.6 results for five prompt conditions on the same 20 layouts (s10100--s10119). Each condition covers 60 brick positions and 40 gaps between adjacent bricks.}
    \label{tab:prompt-ablation}
    \fontsize{8.4}{10.1}\selectfont
    \setlength{\tabcolsep}{2.2pt}
    \renewcommand{\arraystretch}{1.06}
    \begin{tabular*}{\linewidth}{@{\extracolsep{\fill}}lrrrrrrr@{}}
        \toprule
        Condition & \shortstack[r]{Success\\5 / 3~mm} & \shortstack[r]{$E_j$ med/p95\\(mm)} & \shortstack[r]{$E_{\max}$\\med (mm)} & \shortstack[r]{Gap in\\range} & \shortstack[r]{$r_v$ med\\(mm)} & \shortstack[r]{Calls\\med} & \shortstack[r]{Stops\\sc (tot)} \\
        \midrule
        \texttt{no\_recipe} & 19/20 / 16/20 & 1.37 / 3.41 & 1.86 & 40/40 & 0.23 & 43.0 & 6 (14) \\
        \texttt{no\_notes} & 20/20 / 17/20 & 1.12 / 2.92 & 1.69 & 40/40 & 0.18 & 45.0 & 5 (9) \\
        \texttt{base} & 20/20 / 18/20 & 0.97 / 2.39 & 1.31 & 40/40 & 0.25 & 44.5 & 5 (5) \\
        \texttt{handling} & 20/20 / 19/20 & 0.95 / 2.67 & 1.58 & 40/40 & 0.14 & 49.0 & 2 (3) \\
        \texttt{procedure} & 20/20 / 18/20 & 1.14 / 3.05 & 1.56 & 40/40 & 0.22 & 46.0 & 3 (3) \\
        \bottomrule
    \end{tabular*}
\end{table}
\FloatBarrier

\clearpage
\setcounter{figure}{0}
\renewcommand{\thefigure}{S\arabic{figure}}
\renewcommand{\theHfigure}{appendix.\arabic{figure}}

\section{Individual brick errors and wall alignment}
\label{app:diagnostics}
In s10000 and s10009, the evaluator assigned all three Fable bricks to slots based on their final positions. Only one and two bricks, respectively, rose more than 50~mm above their initial height. Thus assignment counts can exceed lift counts in Table~\ref{tab:progress}.

Table~\ref{tab:main-results} reports slot accuracy, the number of successful layouts, and protective stops. The projected gap accounts for brick rotation and differs from the center spacing in the main comparison. Table~\ref{tab:error-decomposition} fits a line only to layouts with three assigned bricks.

\begin{table}[!htbp]
    \centering
\caption{Results on 20 shared layouts. Lift and position rates use all 60 targets. Gap rates use all 40 pairs and the projected gap reference range of 3.6--19.5~mm. A scene passes when all three centers meet the 5~mm criterion. Center and yaw errors use assigned bricks.}
    \label{tab:main-results}
    \fontsize{8.1}{9.8}\selectfont
    \setlength{\tabcolsep}{1.8pt}
    \renewcommand{\arraystretch}{1.06}
    \begin{tabular*}{\linewidth}{@{\extracolsep{\fill}}lrrrrrrr@{}}
        \toprule
        Model & \shortstack[r]{Lifted\\(\%)} & \shortstack[r]{3 / 5~mm\\slots (\%)} & \shortstack[r]{Layouts passed\\(5~mm)} & \shortstack[r]{$E_j$ med/p95\\(mm)} & \shortstack[r]{$|\theta|$ med\\($^{\circ}$)} & \shortstack[r]{Gap in\\range (\%)} & \shortstack[r]{Stop\\scenes} \\
        \midrule
        Diffusion Policy & 100.0 & 13.3 / 23.3 & 0/20 & 7.36 / 31.79 & 0.47 & 47.5 & 9/20 \\
        X-VLA & 100.0 & 1.7 / 1.7 & 0/20 & 26.53 / 57.38 & 2.87 & 12.5 & 11/20 \\
        ACT & 65.0 & 0.0 / 0.0 & 0/20 & 54.03 / 98.96 & 2.48 & 2.5 & 20/20 \\
        SmolVLA & 65.0 & 0.0 / 0.0 & 0/20 & 34.68 / 59.23 & 3.13 & 7.5 & 17/20 \\
        $\pi_{0.5}$ (LoRA) & 3.3 & 0.0 / 0.0 & 0/20 & 39.61 / 39.61 & 59.40 & 0.0 & 10/20 \\
        \midrule
        Opus~5.6 & 100.0 & 95.0 / 100.0 & 20/20 & 0.86 / 2.80 & 0.09 & 100.0 & 3/20 \\
        Fable~5.2 & 95.0 & 71.7 / 91.7 & 18/20 & 1.90 / 6.67 & 0.31 & 97.5 & 17/20 \\
        \bottomrule
    \end{tabular*}
\par\smallskip
    \begin{minipage}{\linewidth}\footnotesize Assigned bricks across 60 slots: Diffusion Policy 48, X-VLA 39, ACT 14, SmolVLA 29, $\pi_{0.5}$ (LoRA) 1, Opus~5.6 60, and Fable~5.2 59. Median absolute projected gap error $|w_k - 10|$ was 0.53~mm for Opus~5.6 and 1.28~mm for Fable~5.2 versus 4.12~mm for Diffusion Policy. Full multi-threshold (1--20~mm) and per-slot spacing tables appear in \ref{app:scoring}.\end{minipage}
\end{table}

\begin{table}[!htbp]
    \centering
    \caption{Linear-fit error decomposition ($v_j \approx \bar{v} + \tan(\Delta\phi)\,x_j$) across all 7 models on the 20 shared main scenes (s10000--s10019), computed over scenes with all 3 bricks assigned. Values report medians and maxima of global lateral shift $|\bar{v}|$, wall-axis orientation error $|\Delta\phi|$, and straight-line residual $r_v$.}
    \label{tab:error-decomposition}
    \fontsize{9.5}{11}\selectfont
    \setlength{\tabcolsep}{3pt}
    \begin{tabular*}{\linewidth}{@{\extracolsep{\fill}}lrrrr@{}}
        \toprule
        Model (20 shared scenes) & \shortstack[r]{3-brick\\scenes} & \shortstack[r]{$|\bar{v}|$ med / max\\(mm)} & \shortstack[r]{$|\Delta\phi|$ med / max\\($^{\circ}$)} & \shortstack[r]{$r_v$ med / max\\(mm)} \\
        \midrule
        Diffusion Policy & 8/20 & 3.69 / 6.95 & 0.96 / 2.55 & 1.19 / 6.63 \\
        X-VLA & 3/20 & 14.16 / 20.51 & 4.97 / 8.30 & 4.43 / 7.80 \\
        ACT & 1/20 & 14.98 / 14.98 & 16.06 / 16.06 & 29.48 / 29.48 \\
        SmolVLA & 1/20 & 10.52 / 10.52 & 1.01 / 1.01 & 3.70 / 3.70 \\
        $\pi_{0.5}$ (LoRA) & 0/20 & -- & -- & -- \\
        \midrule
        Opus~5.6 & 20/20 & 0.46 / 0.86 & 0.10 / 0.36 & 0.24 / 0.72 \\
        Fable~5.2 & 19/20 & 0.99 / 14.48 & 0.15 / 1.21 & 0.36 / 1.84 \\
        \bottomrule
    \end{tabular*}
\end{table}

\FloatBarrier

\begin{figure}[!htbp]
    \centering
    \includegraphics[width=\linewidth]{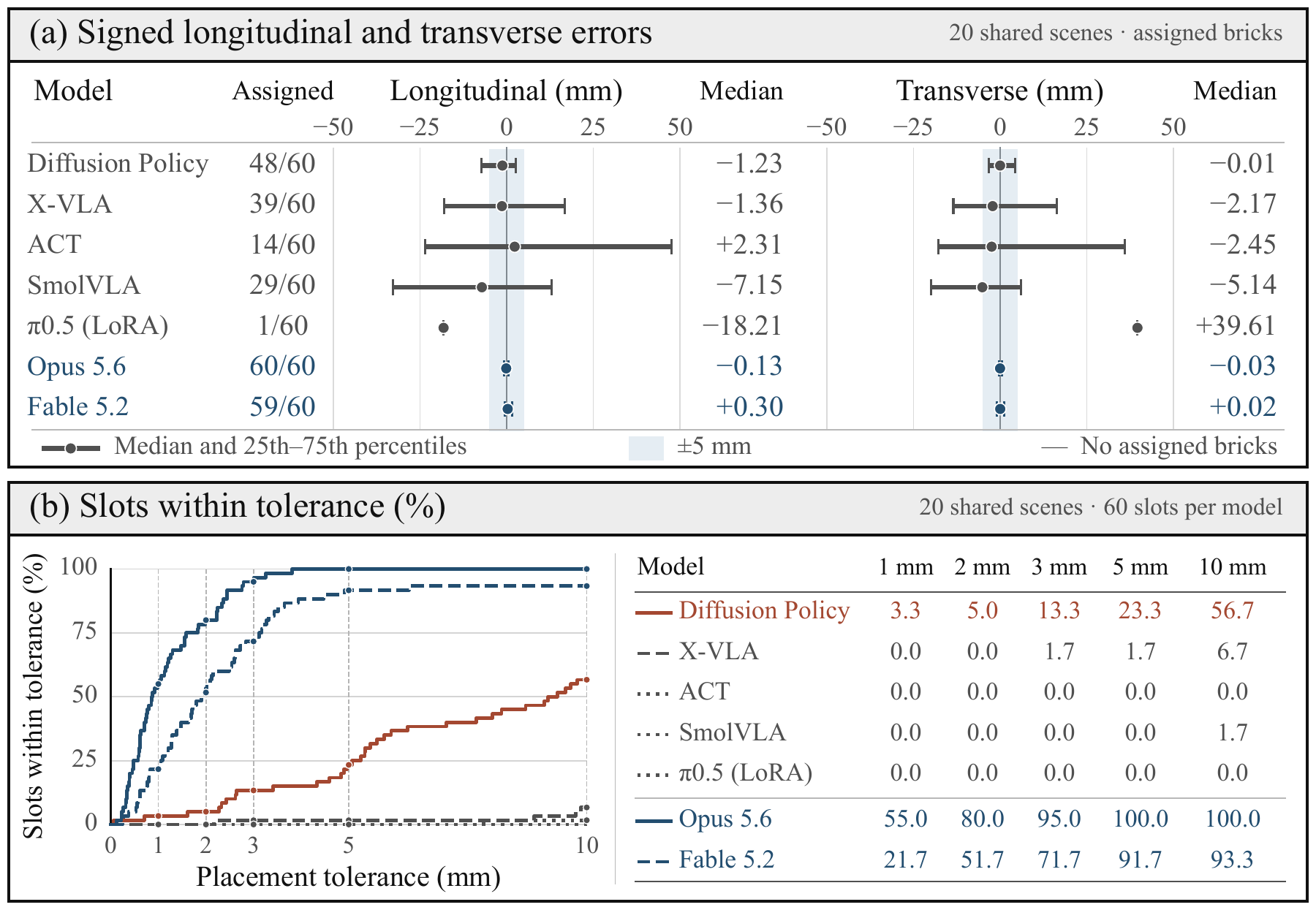}
    \caption{Placement precision across all 7 models in the 20 shared main scenes. (a) Signed longitudinal and transverse errors for assigned bricks (dots mark medians, bars span 25th--75th percentiles, and shading marks $\pm 5$~mm). (b) Percentage of all 60 slots within tolerance along both axes across 0--10~mm (unfilled slots count as misses); the right table lists exact rates at 1, 2, 3, 5, and 10~mm.}
    \label{fig:errors}
\end{figure}

\clearpage
Diffusion Policy and X-VLA each lifted all 60 bricks. They placed 14 bricks and one brick, respectively, within 5~mm (Figure~\ref{fig:errors}). Diffusion Policy filled both positions in 27 adjacent pairs. Of the 18 pairs spaced $200\pm5$~mm apart, only two also had both centers within 5~mm of their targets. The corresponding counts were 40 of 40 pairs for Opus and 33 of 35 for Fable.

\FloatBarrier

\end{document}